# Decentralized coordination and Physics-based accountability of Grid forming inverters through AI-agent representations

Dan Mitrea, Tudor Cioara, Liana Toderean

Computer Science Department, Technical University of Cluj-Napoca,
Memorandumului 28, 400114 Cluj-Napoca, Romania

**Abstract:** The coordination of distributed grid-forming inverters is challenging because independently owned resources must achieve system-level stability and power-sharing objectives using decentralized, and potentially malicious information about local capabilities and operating conditions. In this paper, we address this problem by introducing a decentralized coordination mechanism that combines AI agents, blockchain-based smart contracts, and physics-informed validation. Each AI agent, representing a specific grid-forming inverter, declares the inverter's expected power contribution for each coordination epoch, while smart contracts enforce the coordination rules and maintain an immutable record of declared and observed behaviour. A physics-based detection mechanism, combining cumulative-sum change detection with feeder-level physical constraints, identifies deviations between the agent's declarations and the associated inverter's physical behaviour without interfering with real-time stability dynamics. The AI agents are linked to their corresponding physical inverters through an ERC-8004-based identity and reputation layer offering a verifiable on-chain identity and enabling accountability and adaptive reduction of the inverter's contribution when misbehaviour is detected. Evaluation results using the PTProsumer dataset show that coordination reduces the mean absolute frequency deviation from 133 to 47 mHz under honest operation. When two of four malicious agents collaborate, detection reduces the deviation from 223 to 80 mHz, while incorporating declared uncertainty reduces false penalties from 18 to 6 per day. Experiments with up to 100 inverters demonstrate manageable computational and blockchain overhead.

**Keywords:** AI agents, GFM inverters, blockchain, smart contracts, coordination protocol, malicious behaviour

## 1. Introduction

Power systems are transitioning towards high penetration of renewable energy, and the synchronous generators that were previously setting the operating frequency, are being retired. In a conventional system, the rotating mass of those generators establishes the reference frequency, and grid-following inverters synchronise to it [3]. However, these inverters become less effective as the grid becomes weak or operates in islanded conditions. Grid-forming inverters overcome this limitation by establishing the grid voltage and frequency themselves, allowing inverter-based resources to maintain stable operation and coordinate power sharing even in weak grid or islanded microgrids [4]. Frequency is no longer imposed by a single dominant generator but emerges from the collective behaviour of many independent components, so establishing and maintaining it becomes a problem of decentralized agreement. Primary control mechanisms such as droop and virtual synchronous generator stabilise frequency within milliseconds at each unit, but they act locally and cannot eliminate grid-level errors, or pursue objectives defined across the microgrid [5]. A coordination layer is therefore needed to determine system-level power contributions at a slower timescale while remaining decoupled from the real-time stability dynamics. In the absence of a central operator, this layer must coordinate independently GFM through a decentralized protocol, while accounting for the possibility that the participants are malicious or they may provide untrustworthy information.

With the advent of Artificial Intelligence (AI) techniques, AI agents have become capable of perceiving their environment, predicting future states, and performing actions on behalf of their owners [27]. In a microgrid, such an agent can forecast the production and consumption of the inverter it represents, and declare that forecast to the supervisory layer, which transforms the system from reactive to proactive. However, this delegation changes the nature of the coordination problem. The supervisory layer no longer receives measurements of the system but claims about it by other parties with various objectives, with no means of establishing whether a claim is accurate. An agent may be misconfigured, delayed or intentionally dishonest, and such an agent could misreport their claim to obtain benefits for themselves, distort others, or destabilise the long-term operation of the system [52]. Therefore, the decentralized coordination layer must determine whether reported AI agent reports are physically consistent with the inverter or the microgrid. This motivates a physics-based detection and accountability mechanism to identify malicious or inconsistent declarations and links the resulting evidence to the responsible AI agent.

Existing research has investigated advanced coordination of GFM inverters through optimization-based, game-theoretic, and decentralized approaches [8], [9]. These methods have focused on coordinated power sharing [10], voltage and frequency regulation [8], dynamic performance [10], and stability enhancement [9], particularly under weakly connected microgrids or even islanded. They show that coordination restores frequency, eliminates errors introduced by primary control, and reduces Rate of Change of Frequency (RoCoF). However, most existing coordination strategies rely on the assumption that participating agents are trusted and cooperative, with objectives centred on system stability and optimality. This assumption is not necessarily true in case of in distributed GFM coordination, where the agent may behave maliciously by injecting false information, misreporting local states, or transmitting inconsistent values to different neighbours [32]. In this context blockchain technology provides distributed consensus while facilitating automation through smart contracts and immutable records [33], [34]. Blockchain was successfully used for identity management [35], reputation scoring [36] and decentralized malicious node detection [37]. However, coordinating GFM inverters through blockchain is complex due to latency, overhead and limited transaction throughput, making conventional blockchain architectures unsuitable for directly implementing millisecond-level primary control loops [38]. Therefore, there is a need to separate fast local GFM control from slower blockchain-enabled coordination and consensus functions. AI agents enable local intelligence and proactive coordination while also reducing the need for continuous communication [39]. However, ensuing trust is an open challenge, and holding an agent accountable in the smart grid context requires validating both protocol compliance, such as blockchain signatures and commitments, and physical or energy plausibility. Existing blockchain-based reputation mechanisms [21], [22] primarily assess digital or protocol-level behaviour and therefore cannot distinguish between an honest agent and an AI agent that correctly follows the protocol while providing power, voltage, or frequency values that are inconsistent with the physical state and operating constraints of the smart grid. The emerging ERC-8004 standard [40] addresses part of this problem by providing blockchain-based identity, reputation and validation registries for AI agents. However, it does not define how domain-specific evidence should be generated and evaluated before being recorded as reputation. In a smart-grid setting, this leaves an open question: how can an agent's on-chain reputation reflect the consistency of its declared GFM behaviour with independent electrical measurements and physical grid constraints?

In this paper, we propose a decentralized, physics-aware coordination and accountability architecture for GFM inverters, in which each physical inverter is represented by an AI agent operating under verifiable delegated authority. The proposed architecture explicitly separates fast inverter control from supervisory coordination. The primary GFM control remains local and is implemented using a Virtual Synchronous Generator (VSG), while the proposed coordination mechanism operates asynchronously at the epoch level and therefore does not participate in the millisecond-scale stability dynamics. At each coordination epoch, the AI agent predicts the power contribution of its associated inverter for the next epoch using historical operating data and submits its declared contribution to the coordination protocol. Blockchain is used as an accountability layer rather than as a real-time control mechanism. It provides tamper-proof log of the AI agents declarations, protocol events, and validation outcomes, while an ERC-8004-based identity and reputation layer binds each agent to a verifiable physical inverter asset and records per-epoch objective scores. To address malicious behaviour, the blockchain protocol compliance is evaluated separately from physical consistency. Cryptographic checks verify the integrity and authenticity of agent submissions, while a physics-based detection mechanism combines a cumulative-sum detector with physics rules evaluated against an independent feeder reference. In this way we address the situations in which an agent may submit valid signed commitments while its declared power or frequency behaviour is inconsistent with the measured physical state of the microgrid.

The main contributions of this paper are:

- An architecture based on blockchain and AI agents for GFM coordination. Each AI agent forecasts its inverter's power contribution for the coordination epoch, while the blockchain provides an immutable log and smart contracts-based enforcement of the coordination rules, enabling deviations between declared and actual behaviour to be identified and recorded.

- An epoch-based decentralized coordination protocol for grid-forming inverters, which does not interfere with real-time stability dynamics, but combines cryptographic checks with physical constraint validation to detect malicious inverters and reduce their contribution to the grid stability.

- A physics-based detection and accountability mechanism for malicious inverter agents combining a cumulative-sum detector with physics rules evaluated against an independent feeder reference, while an ERC-8004-based identity and reputation layer links each physical inverter to a verifiable on-chain identity and records per-epoch objective scores.

The rest of the article is organized as follows. Section 2 reviews related work on inverter coordination, Byzantine-robust aggregation, and blockchain-based trust, and positions our contribution against each. Section 3 presents the coordination mechanism, presenting the AI agent model for GFM, their integration with the blockchain network, then continues with the physics-based validation, physical setpoint agreement and the reputation-based accountability mechanism. Section 4 reports the experimental evaluation, coordination effectiveness, prediction uncertainty impact on the protocol, and reputation dynamics under adversarial action. Finally, Section 5 presents discussions related to security, performance and effectiveness, then Section 6 concludes the article.

## 2. Related work

We have organized the literature study around the three main contributions of this paper. First, we review decentralized and distributed coordination strategies for GFM inverters, focusing on approaches for frequency regulation, and coordinated operation, as well as their assumptions regarding cooperative and trusted participants. Second, we examine methods for detecting malicious behaviours in distributed smart-grid systems, with focusing on consensus and physics-based approaches. Third, we review blockchain-based coordination, identity, and reputation mechanisms for AI agents, looking on their applicability to GFM and their ability to link digital agent behaviours with energy assets.

Traditional Grid-Following (GFL) inverters, which operate as current sources and rely on the frequency provided by synchronous generators, cannot regulate frequency on their own and are susceptible to instability in weak grids characterized by high impedance and low Short-Circuit Ratios [3]. Such resources prioritize power tracking and require a strong reference from the grid. To address these problems, Grid-Forming (GFM) inverters have emerged. GFM inverters [1] operate as voltage sources with low impedance, regulating internal voltage and frequency to form the grid. In this way, they offer virtual inertia, black-start capability, and stability in low-inertia scenarios or islanded microgrids [4].

GFM inverters require specific mechanisms that imitate the physical behaviour of synchronous generators [2]. The most mature technique is Droop Control, which adjusts frequency and voltage linearly, imitating the P–f and Q–V characteristics of synchronous generators to share the load without communication [5]. Droop control is effective for synchronization but has no inertia control and can lead to abrupt frequency changes. Virtual Synchronous Generator (VSG) imitates the swing equations and electromagnetic dynamics of synchronous generators, providing synthetic inertia and damping and offers more stable frequency compared to simple Droop Control [6]. Another relevant technique is Virtual Oscillator Control (VOC), which utilizes nonlinear oscillator dynamics to achieve instantaneous synchronization without signal processing delays.

To mitigate the limitations of primary control mechanisms and to also enhance their influence, additional layers of control and coordination have been explored. They have been aggregated into a three-level hierarchical control architecture [7]: (1) the primary control mechanism stabilizes the microgrid at an interval of milliseconds to at most 1-2 seconds; (2) the secondary control is one layer above primary, aiming to identify deviations in frequency and local voltage and remove them; (3) the tertiary control is more of a coordinator and supervisor, analysing lower level operations and pairing protocol verification with economic incentives. We have identified several contributions that address the coordination of both GFM-GFM and GFM-GFL inverters and improves their influence on the grid compared to just primary control mechanisms.

The authors in [8] propose a control strategy for coordinating GFM and GFL inverters to optimally restore system frequency while minimizing costs. The solution targets modern power systems with 100% inverter-based systems, which pose low inertia and fast dynamics. The solution leverages the Projected Primal-Dual Gradient method to handle coordination as an optimization problem that leverages physical system dynamics. The solution incorporates inverter power capacity limits and line thermal constraints, while operating only on local measurements and neighbour-to-neighbour communication. In [9], Mean Field Games (MFG) theory is applied to coordinate a population of GFM and GFL inverters, treating the interaction as a competitive game where each inverter chooses their strategy based on a broadcasted average signal. To handle large populations of inverters, communication overhead is minimized. A broadcast centre monitors aggregated outputs and sends the signal, and each inverter chooses strategy based on the signal and their local states. The objective function of each inverter balances power supply revenue, frequency regulation service, and operational losses. The authors in [10] leverage a Leader-Follower Consensus control scheme for secondary control in 100% inverter based microgrids, where GFM inverters are leaders in setting voltage/frequency, and GFL inverters follow. GFL inverters are assumed to have „headroom” to adjust their output slightly based on the output of the leaders. Droop control is used for primary control, and the solution is showed to outperform GFM-only coordinated methods by achieving full frequency restoration and accurate power sharing, while also resisting communication failures, intermittency or „plug-and-play” events. Advanced internal regulation is used in [11] to handle GFM coordination in islanded microgrids or even in grids where inverters exist alongside SGs. The architecture integrates droop control, with signal modulation and current loops to emulate synchronous generator behaviour. In a decentralized synchronization mechanism, peer-to-peer operation successfully addresses GFM vulnerabilities. To do this, they feature a DC current controller to prevent DC-link instability and an AC current regulator that manages overcurrent during faults. These works address coordination but assume all inverters are honest and rely on centralized or broadcast-based signalling.

These works establish that coordination above the primary layer restores frequency and improves power sharing. All of them assume that participants report their state honestly, and they rely on centralized or broadcast signalling to distribute the coordination signal. None addresses a participant that deliberately misreports, to disrupt the system either socially or economically [12].

Malicious inverters in microgrids can attack the coordination layer in several ways. False Data Injection (FDI) attacks modify measurements or predictions to bias the dispatch decision in the attacker's favour or to destabilize the grid [45]. Protocol-level attacks include missing submissions, late reveals, or violations of physical constraints such as ramp rate. More subtle attacks include coordinated bias, where two or more inverters inflate their predictions together to shift the peer-consensus reference, and stealthy drift, where a single inverter introduces a small, persistent bias that stays within physical bounds. The detection literature has developed several families of techniques to handle these attacks. Classical bad-data detection in power systems uses residual-based tests such as Chi-squared or CUSUM on the difference between measured and estimated values [41] and has been extended to Kalman-filter-based detectors for smart grids [46]. In parallel, the federated learning community has developed Byzantine-robust aggregation rules such as Krum [42] or coordinate-wise median and trimmed mean [43]. [49] strengthens these rules by applying them recursively, first selecting a subset of contributions and then aggregating that subset with a trimmed mean, but it requires at least $4f + 3$ participants to tolerate $f$ Byzantine ones. [50] targets colluding adversaries instead, down-weighting participants whose contributions are mutually too similar, under the assumption that honest participants are diverse. Both remain peer-based, because their reference is the set of submissions itself, so their guarantees hold only below a bounded Byzantine fraction. FLTrust [47] departs from this by bootstrapping the aggregation from an independent trusted reference, which avoids the breakdown-point limitation of peer-only methods. However, these techniques have been developed for state estimation and for federated model training, where the quantity under test is a measurement or a model update. None has been applied to a coordination loop in which the quantity under test is a forecast declared by a participant and checked against a physical reference before it is acted upon.

Blockchain technology [13], [14] provides a basis for detecting malicious nodes in distributed systems without relying on a centralized authority [15]. The first property it offers is a shared immutable ledger [16], [17], which enables auditability and non-repudiation, since declared actions and measurements remain permanently verifiable and are attributable to on-chain identities, so misbehaviour such as equivocation [18] or repeated deviation can be traced to a specific actor. The second is programmability through smart contracts [19], which enforce rules deterministically on chain and can therefore express coordination logic, verification conditions and penalty enforcement through reputation [20]. Recent work has seen blockchain-based coordination and malicious node detection in wireless sensor networks (WSNs), replacing centralized monitored architectures with distributed ledger-enabled trust [21]. Traditional WSN hierarchy is mapped on a consortium blockchain where certain nodes or cluster heads act as certificate authorities and verification entities, while sensors act as entities that generate transactions [22]. Locally, compute performance metrics are computed such as forwarding rate (FR) or response time (RT) and then posted on chain through smart contracts. They are aggregated into reputation indicators through weighted scoring functions, and malicious nodes are identified when reputation falls below predefined thresholds. Blockchain is not used to execute real-time control, but rather to ensure tamper proof logging, distributed verification and decentralized voting.

The convergence of blockchain and AI has attracted growing interest, because it pairs decentralized trust with autonomous decision-making [23], [24]. The directions in which the two are combined include data security, trust in robotic decisions, collective decision making, decentralized intelligence, and decentralized autonomous organizations [25], [26]. AI agents are entities capable of perceiving their environment and acting upon it to achieve given goals [27], and when several operate in a shared environment they can coordinate to solve problems no single agent handles alone [28]. One core challenge of multi-agent systems is operating under heavy resource constraints. For example, when considering the huge number of distributed agents that must coordinate e-bikes, a lightweight agent could be used on each bike that takes some decisions locally [29]. By making local computations and aggregating less data in cloud, the agents significantly reduced battery usage on bikes compared to cloud-only systems, while also improving latency of data handling. Besides local computations, multi agent systems (MAS) can perform more complex tasks, such as coordinated learning, communication and cooperation, and conflict-of-interest resolution [30].

As AI agents begin to transact and coordinate with one another without human supervision, establishing trust between them becomes a prerequisite rather than a refinement. ERC-8004 is an open standard proposed by the Ethereum Foundation for this purpose [31]. It defines registries for identity, reputation and validation, allowing an agent to accumulate verifiable reputation across platforms without a centralized gatekeeper. The registries specify where identity and reputation are recorded, but not the evidence that should populate them. In a system where agents represent physical assets, that evidence must come from the assets themselves, and the blockchain trust systems surveyed above supply only digital behaviour such as message delivery and response time.

The state of the art analysed lacks an integrated coordination framework that links GFM agent declarations to physical validation, detection, and accountability within the coordination loop. Existing research addresses coordination, anomaly detection, physical validation, and accountability mainly as separate problems. Coordination mechanisms for GFM inverters achieve frequency restoration and power sharing but generally treat every participant as honest. Detection methods identify inconsistent reports but have been developed for state estimation or model aggregation rather than for a coordination loop that acts on the reports it receives. Blockchain identity and reputation systems attribute behaviour to a persistent identity, but score protocol compliance rather than physical plausibility, so an agent that follows the protocol while declaring impossible values remains unpenalized.

## 3. Coordination mechanism

The coordination architecture and mechanism are presented in Figure 1. GFM inverters are physical devices that run virtual synchronous generator (VSG) primary control, that runs continuously. Each inverter is paired with an AI agent composed of three parts. The first is a neural network running off chain, which forecasts the net power of the inverter for the next epoch. The second is an identity token issued through the ERC-8004 Identity Registry, whose metadata describing the agent is stored on the InterPlanetary File System (IPFS). The third is the Inverter smart contract, through which the agent takes part in the protocol and which holds its current reputation.

The protocol is executed in epochs, and in each epoch, a predefined sequence of steps takes place, in a specific order. First, all registered agents have a time window to post their predictions, paired with other relevant metadata such as timestamp, prediction uncertainty and status. To avoid malicious actors observing what others are posting and adjusting their values based on that, the protocol employs a commit-reveal mechanism, where agents have a designated time window to first post a hash of all that data, and then another time window to reveal the actual values on-chain. Basic protocol validation is executed in each inverter smart contract, such as time window and registered device capability. Then, a global coordinator smart contract takes all agent prediction values and performs a physics-based detection phase, verifying them against an independent microgrid feeder measurement, their previous values and their neighbours’ values. The results of these validation phases directly influence the physical inverter setpoint, which are the actual power amounts that each inverter should inject or absorb from the grid following the protocol execution. These values are forwarded to each agent, which feeds the power values to the primary control mechanism of each inverter. Finally, based on all the validation phases and the setpoint agreement, the reputation of each inverter is recorded in the Reputation smart contract from the ERC-8004 standard.

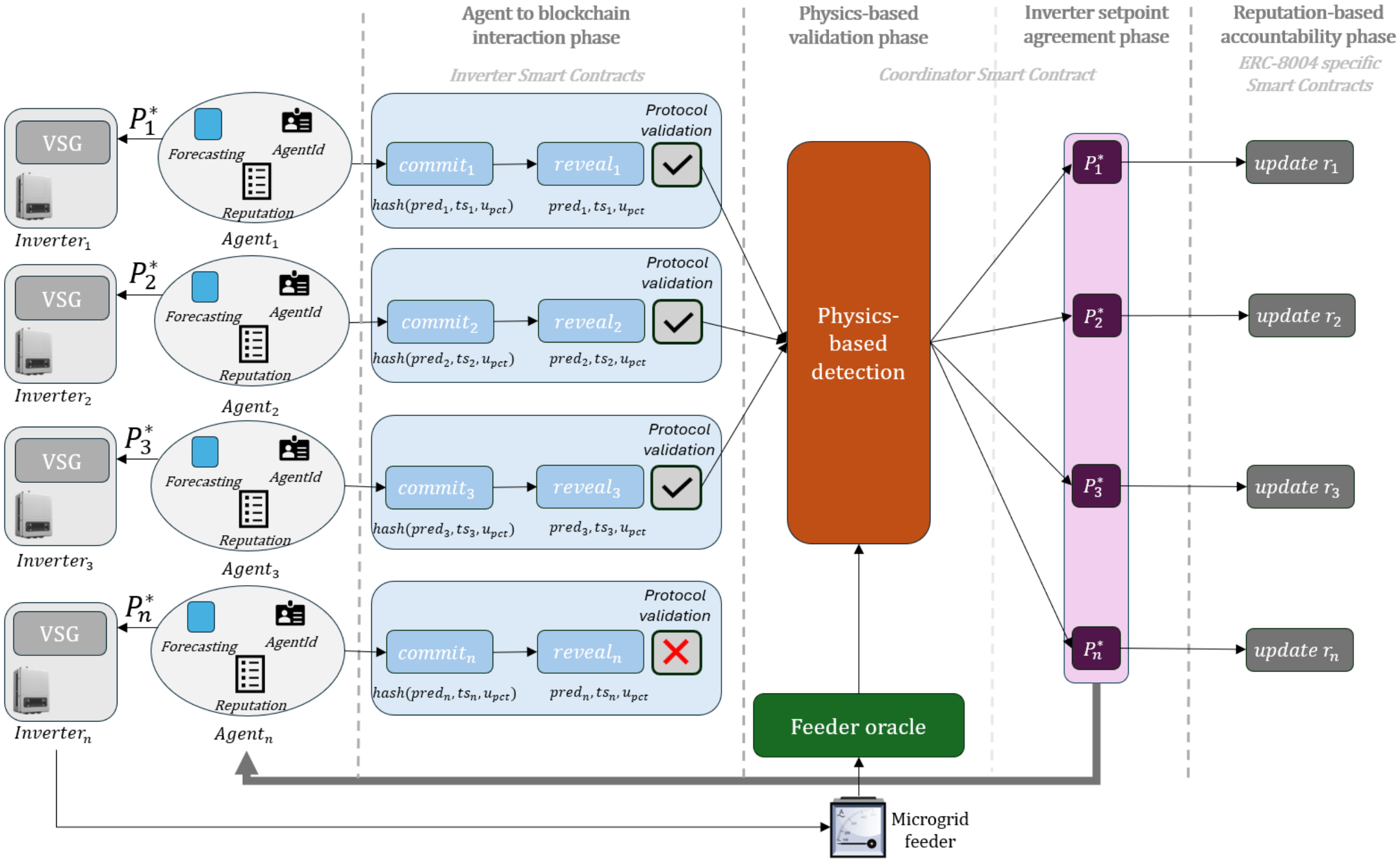

*Figure 1. Coordination sequence per epoch*

We consider each physical inverter to interface local generation, storage, and loads with the microgrid feeder. Operating in grid-forming mode, each inverter establishes the local voltage and frequency reference rather than relying on an external grid reference, making coordinated operation important. The dispatchable resource behind the inverter is the storage it controls, so the power it can deliver in an epoch is limited by its rating and its state of charge rather than by its instantaneous generation. Each inverter registers its rated active power $P_{rated,i}$ and its maximum ramp $\Delta_i^{ramp}$ with a Microgrid Registry smart contract at enrolment. The Microgrid Registry is a smart contract owned by the microgrid operator, which keeps track of all inverters in the microgrid. These values limit the setpoints the coordinator may assign and serve as the normalisation base for the physics-trust detector. Once declared and recorded on the blockchain, these limits remain fixed for the coordination epoch, preventing agents from modifying their declared operating bounds after observing their evaluation conditions.

Inverters apply VSG control, which emulates the swing dynamics of a synchronous machine [6]:

$$J\frac{d\omega_i}{dt} = P_i^{\star}(e) - P_i^{meas}(t) - D(\omega_i(t) - \omega_0) \tag{1}$$

Where $J$ is the virtual inertia constant, $D$ is the damping coefficient, $\omega_i(t)$ is the instantaneous angular frequency, $\omega_0$ is the nominal angular frequency, $P_i^{meas}(t)$ is the measured active power output, and $P_i^{\star}(e)$ is the supervisory active power reference applied during epoch e. The frequency of the inverter deviates from nominal whenever its output does not match the reference it was assigned, and the deviation is opposed by the damping term at a rate governed by the time constant $\frac{J}{D}$. Angular frequency and measured active power are continuous quantities sampled at the primary control timescale, while the supervisory reference is computed once per epoch and held constant throughout it. Primary control requires no communication with any other layer, so an inverter continues to operate under VSG control alone if coordination is unavailable for an epoch.

Coordination is executed over epochs, where $e \in \{1, 2, \ldots\}$, each with a start time and a fixed duration $T_e$. Within an epoch, the feeder oracle posts the microgrid measurement, the coordinator derives the epoch target, agents commit and then reveal their declarations, and the coordinator finalizes detection and computes the dispatch for the following epoch. The oracle measurement reaches the coordinator without passing through the agents, so the reference used for detection is independent of what the agents declare. The dispatch target for epoch $e + 1$ must be on chain before epoch e + 1 begins, so the participation windows and the coordinator operations must together fit within $T_e$:

$$T_e \geq \Delta_c + \Delta_r + 4B \tag{2}$$

Where $\Delta_c$ and $\Delta_r$ are the commit and reveal windows and B is the block period of the deployment network. The four coordinator operations, which are oracle posting, target computation, detection finalization and dispatch computation, are sequential and each requires one block.

The measurement point reports to the blockchain each epoch, through the Feeder Oracle smart contract:

$$\left(P_{net}, (e),\ f_{PCC}(e)\ m(e)\right) \tag{3}$$

where $P_{net}(e)$ is the net active power at the Point of Common Coupling (PCC), which represents the common bus to which all inverters connect and the connection point to the main grid. Regarding $P_{net}(e)$, $> 0$ means consumption exceeds generation, the microgrid is in deficit and imports, $< 0$ means generation exceeds consumption, the microgrid exports. $f_{PCC}(e)$ is the measured PCC frequency, and $m(e) = (P_1^{meas}(e), \ldots, P_N^{meas}(e))$ is the vector of per-inverter active power measurements taken by operator-owned metering at each inverter terminal.

The capacity share of inverter i is derived from this vector and posted with it:

$$share_i(e) = \frac{P_i^{meas}(e)}{\sum_{j=1}^{N} P_j^{meas}(e)} \cdot 10000 \tag{4}$$

Shares are expressed in basis points and recomputed each epoch. They are derived from physical metering, not from inverter submissions, so an inverter cannot influence its own share by misreporting.

The coordination target for epoch $e$ is the power the inverter fleet must inject to bring the feeder to balance:

$$P_{req}(e) = -P_{net}(e) \tag{5}$$

A positive deficit therefore produces a negative target, which the inverters serve by generating. The target sets how much power the fleet must supply in total, and it is computed from the feeder measurement alone. The declarations submitted by the agents do not set it in any form. They determine only how that total is divided among the inverters, and how much any single inverter can be assigned.

## 3.1. AI agents for Grid-Forming Inverters

We pair each inverter with a dedicated AI agent that runs off chain. The AI agent reads the local measurements of its microgrid, forecasts consumption and production separately for the next epoch, and derives the predicted net power from the two. It then declares the result on chain, where it is used for coordination and validation.

The prediction mechanism of each GFM inverter associated agent relies only on the microgrid local measurement history, without considering grid level measurements or neighbour values. Predicting net power flow of inverters can be difficult as it is a mixed data stream of two distinct processes: microgrid consumption and production, which is linked weather variables like solar irradiance. Therefore, we have decoupled these data signals into separate profiles and forecasted them individually using a neural network model run by the AI agent.

The network predicts residuals relative to persistence for both PV production and consumption, with each head predicting a correction to the most recent observation of its respective signal:

$$\mu_{prod}(e+1) = P_{prod}(e) + \Delta_{prod},\ \mu_{cons}(e+1) = P_{cons}(e) + \Delta_{cons} \tag{6}$$

where $P_{prod}(e)$ and $P_{cons}(e)$ are the most recent measurements of the two signals, and $\Delta_{prod}$ and $\Delta_{cons}$ are the corrections emitted by the two heads. Each head emits a second output alongside the mean, the logarithm of a standard deviation, so that the network declares its own confidence. The model is trained with the Gaussian negative log-likelihood of both heads:

$$\mathcal{L} = \sum\nolimits_{s \in \{p,rod\ cons\}} \frac{1}{2}\left(\log \sigma_s^2 + \frac{(y_s - \mu_s)^2}{\sigma_s^2}\right) \tag{7}$$

Where $y_s$ is the measured value of signal s in the epoch being predicted, $\mu_s$ is the predicted mean, and $\sigma_s$ the predicted standard deviation. The first term penalises a large, declared uncertainty, and the second penalises a prediction error scaled by that uncertainty, so a small $\sigma_s$ is rewarded only when the corresponding mean is accurate and a confident prediction that proves wrong is penalised heavily. As a result, uncertainty is learned from the data rather than estimated from signal volatility after the fact, and it adapts to operating conditions in which the model is genuinely less certain. The predicted standard deviations are bounded below and above, so that no declaration can claim perfect confidence or unbounded tolerance.

The predicted net power is calculated as the difference between predicted consumption and predicted production, with each clipped at zero. The agent then derives two uncertainty measures from the two standard deviations:

$$P^{pred}(e+1) = \max(0, \mu_{cons}) - \max\left(0, \mu_{prod}\right) \tag{8}$$

$$u^{W}(e+1) = \sqrt{\sigma_{prod}^2 + \sigma_{cons}^2} \tag{9}$$

$$u^{pct}(e+1) = \frac{u^{W}(e+1)}{\max\left(|P^{pred}(e+1)|, P_{floor}\right)} \cdot 10000 \tag{10}$$

The absolute uncertainty $u^{W}$ is expressed in watts and combines the two standard deviations under the assumption that production and consumption vary independently over a single epoch. Longer-term dependencies between the two exist, since production peaks at solar maximum while consumption is typically lowest at that time, but they act over timescales of hours and have limited influence at the one-minute epoch. The relative uncertainty $u^{pct}$ is expressed in basis points, with the floor $P_{floor}$ preventing an unbounded ratio when the predicted net power is close to zero.

A separate model is trained for each inverter on that inverter's own history, so no measurement is shared between agents during either training or inference. An agent requires thirty epochs of history before it can form a complete feature vector and falls back to persistence with a fixed uncertainty until that history accumulates.

## 3.2. Smart contracts and blockchain integration

The link between the AI agent and the physical GFM inverter is managed by a smart contract. Each inverter is represented on chain by an *inverter smart contract* instance, which is the channel through which the AI agent participates in the coordination protocol. The agent submits its commitment and its declaration to smart contract, and the contract holds everything the protocol knows about the inverter: its registered capabilities, its current declaration, its reputation, its weight, and its strike count. The contract also performs the first stage of validation, so a declaration that exceeds the capabilities of the inverter is rejected and the values do not go to the next coordination phase.

The protocol relies on two registry contracts, both deployed and owned by the microgrid operator. The *Microgrid Registry Contract* records which inverters are authorised to take part in coordination, the capabilities each one registered at enrolment, and the topology of the microgrid which is used to determine the neighbours of each inverter. Only the operator can use and modify this smart contract, so no agent can enrol itself, change its declared capabilities or choose its own neighbours.

The *Identity Registry Contract*, defined by the ERC-8004 standard, gives each agent a verifiable on-chain identity and links that identity to the inverter it represents. This contract mints an ERC-721 token whose identifier is the agent identifier, only if the inverter has already been enrolled and active in the Microgrid Registry, ensuring an agent cannot exist in the protocol without a physical asset associated to it. The *Identity Registry* Contract stores four associations for each agent identifier, described in Table 1. The first links the agent to the inverter it represents. The second links it to a signer key, which the agent uses to sign messages sent outside the blockchain, so the key that controls its identity token never has to be used. Third, a link to the agent card, a small file stored on IPFS that describes the agent, together with a hash of that file so anyone can check that it has not changed. The fourth records who owns the identity token, which is the microgrid operator, since the operator mints it at enrolment.

*Table 1. Identity Registry Contract bindings*

| Association | Mapping | Role |
| --- | --- | --- |
| Agent to inverter | $agentIdOf, inverterOf$ | Operational identity used in detection and events |
| Agent to signer | $signerOf$ | EIP-712 authorisation for off-chain feedback |
| Agent to metadata | $tokenURI, metadataHashOf$ | Agent card describing capabilities and endpoints |
| Identity ownership | $ERC721\ ownerOf$ | Holder of the identity token, the operator at mint |

Three other smart contracts compose the protocol. The *Feeder Oracle* contract is owned by the microgrid operator and records the feeder measurement that the operator posts each epoch.

The *Coordinator* contract runs the global phases of the protocol, by performing physics-based validation of declarations forwarded by each *Inverter*, updates the reputation of each agent, and computes the setpoint of each *Inverter* for the next epoch. It stores the per-Inverter capacity shares derived from the feeder measurement, the detection counters of each inverter, and the assigned setpoints. Finally, the *Reputation Registry* is another ERC-8004 specific smart contract and keeps the score assigned to each agent in every epoch as a public record. Commitments, declarations and setpoints are rewritten each epoch for blockchain gas efficiency. Reputation, weight, penalty counts, detection counters and registry scores persist across epochs and together, form the accumulated history of the agent.

GFM associated agent participation in an epoch is governed by a commit-reveal mechanism, with separate commit and reveal windows, ensuring fair and verifiable submission of AI-agent predictions.

Each agent declares, for the epoch e + 1, the participation tuple:

$$A_{DT} = (P_i^{pred}(e+1), f_i^{pred}(e+1), u_i^{pct}(e), u_i^{w}(e), ts_i, status_i) \tag{11}$$

Where $P_i^{pred}$ is the predicted net power of the inverter, $f_i^{pred}$ is the predicted frequency at its terminals, $ts_i$ is the timestamp of the declaration, and $status_i$ indicates whether the inverter is operational and available for dispatch. The agent declares its uncertainty in two forms: a relative value $u_i^{pct}$, which scales the allocation trust, and an absolute value $u_i^{W}$ expressed in watts, which sets the per-inverter detection slack.

In the *commit window*, the agent of each inverter submits a cryptographic commitment to this tuple:

$$c_i(e) = \mathcal{H}(A_{DT}, n_i) \tag{12}$$

Where $\mathcal{H}$ is a cryptographic hash function and $n_i$ is a random nonce preventing brute-force reconstruction of the declaration from the commitment. The inclusion in the hash of the epoch number binds the commitment to a single epoch, so a commitment cannot be replayed later.

In the *reveal window* the Inverter smart contract validates each submission and rejects it if: (i) no commitment exists for the epoch, (ii) the declared target epoch is not the epoch that follows, (iii) the recomputed hash does not match the stored commitment, (iv) the reveal window has closed, and (v) the inverter has already revealed. Afterwards the Inverter smart contract checks each declaration against the inverter’s registered capabilities and previous declaration. The conditions are specified in Table 2. The failed checks are recorded as rejected and are not forwarded to the coordinator smart contract.

*Table 2. Capability conditions validated during the commit-reveal mechanism*

| Check | Inverter smart contract capability conditions |
| --- | --- |
| Rated power | $\lvert P_{pred} \rvert$ exceeds $P_{rated}$ |
| Ramp | Change from the last accepted declaration exceeds $ramp_{Pmax} * T_e$ |
| Frequency bounds | $f_{pred}$ lies outside $[f_{min}, f_{max}]$ |
| Status | Status is outside of the defined set |
| Uncertainty | $u_{pct}$ or $u_W$ exceeds its permitted maximum |

There are two levels of penalty in the inverter checks. Exceeding the rated power, the ramp capability or the frequency limits means the agent claims something the inverter cannot do physically, so it receives a larger, *capability penalty.* An invalid status or an uncertainty above its maximum represents a badly formed declaration, so the agent receives a smaller, *format penalty*. A value exactly at the limit is accepted. If all checks pass, the *Inverter* contract forwards the declaration to the c*oordinator* contract, which records it for the current epoch and sets the declared power as the next ramp baseline. Rejected declarations do not update this baseline, preventing agents from shifting their reference through false submissions. The nonce and commitment hash are used only for verification and are not forwarded to the coordinator contract.

### 3.3. Physics-based validation

The local checks described in the previous section verify that declarations are well formed and within the inverter’s registered capabilities, but do not assess their physical consistency. Therefore, in this section, we present the physics-based validation mechanism for identifying declarations that are inconsistent with the observed physical state of the microgrid, which runs in the global *Coordinator* smart contract, and is presented in Figure 2.

**Input:** $e$ — epoch number, $feederReading, invs$ — active inverters

**Output:** soft penalties applied to inconsistent inverters

**Begin**

1. $\textbf{foreach}\ inv\ in\ invs\ \textbf{do}$
2. $\quad p \leftarrow currentEpochParticipation[inv]$
3. $\quad \textbf{if}\ not\ p.submitted\ \textbf{then}\ continue\ /////\ missing\ or\ locally\ rejected$
4. $\quad P_{exp} \leftarrow feederReading.P_{net} \cdot share_{bps}[inv] / 10000$
5. $\quad r \leftarrow p.P_{pred} - P_{exp}$
6. $\quad /////\ Channel\ 1: CUSUM\ on\ the\ accumulated\ residual$
7. $\quad k \leftarrow effectiveSlack(p.u_W)$
8. $\quad cusum_{hi}[inv] \leftarrow max(0, cusum_{hi}[inv] + r - k)$
9. $\quad cusum_{lo}[inv] \leftarrow max(0, cusum_{lo}[inv] - r - k)$
10. $\quad \textbf{if}\ max(cusum_{hi}[inv], cusum_{lo}[inv]) > CUSUM_THRESHOLD_H\ \textbf{then}$
11. $\quad\quad addSoftPenalty(inv, REP_DECAY_CUSUM); resetCusum(inv); cusumAlarm[inv] \leftarrow true$
12. $\quad /////\ Channel\ 2: physics-trust\ anchor\ on\ the\ instantaneous\ deviation$
13. $\quad \textbf{if}\ |r| \cdot 10000 / P_{rated}[inv] > PHYSICS_DEV_BPS\ \textbf{then}\ physicsSuspicion[inv]++$
14. $\quad \textbf{else}\ decrement(physicsSuspicion[inv])$
15. $\quad \textbf{if}\ physicsSuspicion[inv] \geq PHYSICS_PERSIST_M\ \textbf{then}$
16. $\quad\quad addSoftPenalty(inv, REP_DECAY_PHYSICS); physicsSuspicion[inv] \leftarrow 0; physicsAlarm[inv] \leftarrow true$
17. $\quad /////\ Channel\ 3: deviation\ from\ the\ trusted\ neighbour\ median, in\ per-unit\ terms$
18. $\quad updateSuspicion(inv, peerDeviation(inv, trustedNeighbours(inv)))$
19. $\quad /////\ Two-witness\ gate: a\ peer\ alarm\ penalises\ only\ if\ a\ feeder\ channel\ agrees$
20. $\quad \textbf{foreach}\ inv\ in\ invs\ \textbf{do}$
21. $\quad\quad \textbf{if}\ peerPersistent(inv)\ and\ (cusumAlarm[inv]\ or\ physicsAlarm[inv])\ \textbf{then}$
22. $\quad\quad\quad addSoftPenalty(inv, REP_DECAY_SOFT); resetSuspicion(inv)$

**End**

*Figure 2. Physics-based validation mechanism implementation.*

For each inverter that passes the eligibility checks, the coordinator first determines its expected power contribution by allocating the measured feeder power imbalance according to the inverter's share of the total available capacity (line 4). It also computes a residual value, representing the difference between the declared prediction and this expected value (line 5). The expected value comes from the operator’s metering device, so an agent cannot lie and change it. However, the metering device reports the value from the previous epoch, and the prediction is for epoch $e + 1$, so the residual can be formed from the bias the agent introduces, or from the normal change in load or generation between consecutive epochs.

The first physics-based validation mechanism leverages a cumulative sum detection system (CUSUM) [44] (lines 7-11). This mechanism looks for agents that declare slightly more, or slightly less, in multiple consecutive epochs. A single deviation of this kind is small enough to pass as a normal forecast error. However, if errors are honest, they should cancel out over time, because some would be slightly more, and some slightly less. A deliberate bias, though, keeps adding up in any direction, so the CUSUM detector tracks this running total, by keeping two running sums of the residual, one for positive drift and one for negative drift (lines 8-9). Before adding each residual, it subtracts a value called *slack* $k$, that absorbs normal forecast errors. When either sum crosses the detection threshold, the inverter receives a soft penalty, and the sum is reset (lines 10-11). The slack must be larger than the normal epoch-to-epoch variation of each inverter, variation which can be very different between inverters. So, a single slack for the whole microgrid could be either too small for the least predictable inverter or too large for the rest.

Each agent already declares, in Watts, how large it expects its own forecast error to be, as an absolute uncertainty value, telling the detector how much deviation is normal for that inverter. We therefore compute an adaptive slack value for each inverter, scaled to the absolute uncertainty each agent declares (line 7):

$$k_i(e) = \min(k_{max}, \max(k_{min}, \alpha * u_i^W(e)\,)) \tag{13}$$

Where $\alpha$ sets how many multiples of the declared uncertainty are treated as normal error in each epoch. Honest forecast errors regularly exceed one uncertainty deviation, so α is set above one. $k_{min}$ is the smallest slack any inverter receives, so that very confident agents are not penalised for ordinary noise, and $k_{max}$ is the largest tolerance any declaration can obtain. In this mechanism, only the slack adapts, but the detection threshold stays the same for every inverter, because it defines how much bias must accumulate before an alarm, and this limit should not depend on how well an agent forecasts. However, an agent could declare a large uncertainty intentionally, to widen its own slack. We have defined two mechanisms that tackle this: a higher declared uncertainty reduces the dispatch share the agent receives, and the coordinator penalises an agent whose declared uncertainty stays well above its actual error.

The second physics-based validation channel looks for large deviations (lines 13-16). It divides the absolute residual by the rated power of the inverter and compares the result with a fixed fraction of that rating (line 13). Every epoch above this fraction increases a persistence counter, and every epoch below it, decreases the counter (lines 13-14). When the counter reaches its threshold, the inverter receives a soft penalty, and the counter is reset (lines 15-16). Therefore, it reacts to large deviations in either direction, while the CUSUM detection channel reacts to small deviations that keep the same sign, so each channel covers a different validation aspect.

The third physics-based validation channel is a neighbour-median check (line 18), which compares each inverter with its neighbours, and it is not using the feeder. Consequently, a group of neighbouring inverters could collude by reporting consistent but false values. For this reason, a disagreement with neighbouring declarations alone is not sufficient to penalise an inverter. It starts with a neighbour median power check, which divides every prediction by the capacity share of its inverter, so inverters of different sizes are compared on the same scale, and measures how far the neighbour median is. The frequency check compares the predicted frequency with the neighbour median. In both checks, a deviation beyond the tolerance increases a suspicion counter, and a deviation within it decreases the counter.

Finally, all inverters have passed the validation checks, a second pass executes a two-witness rule, which turns peer suspicions into penalties (lines 20-22). An inverter receives a soft penalty only if its peer counter has reached the persistence threshold and one of the two feeder-based channels raised an alarm for the same inverter in the same epoch (lines 21-22). A peer alarm alone never leads to a penalty, so malicious neighbours that collaborate cannot push an honest inverter out by agreeing with each other.

## 3.4. Inverters setpoint agreement

After the validation process is finalized, the coordinator computes the active power setpoints of each *Inverter* for the following epoch. The computation proceeds in four steps: it corrects the target for the tracking error observed in the current epoch, determines which inverters are eligible, weights each eligible inverter by how far it is trusted and how much it offered, and bounds the resulting setpoint by the physical limits of the inverter.

The target is derived from the feeder measurement alone and therefore assumes that the fleet delivered what it was assigned in the previous epoch. The coordinator corrects for the residual difference:

$$e_P(e) = \text{clamp}\left(P_{net},(e) - \sum_{i \in \varepsilon(e-1)} P_i^{\star}(e) \ \pm E_P^{corr}\right) \tag{14}$$

$$P_{req}^{eff}(e) = P_{req}(e) - e_P(e) \tag{15}$$

where $e_P(e)$ is the tracking error left by inverters that did not deliver their assigned setpoint, and $E_P^{corr}$ is a configurable correction limit expressed in watts, which prevents a single epoch of poor tracking from dominating the following target. The corrected request is then divided among the inverters in the eligible set $\varepsilon(e)$. Each eligible inverter is weighted by a trust term combining its registered weight, its reputation, and the uncertainty it declared for the epoch:

$$w_i^{eff}(e) = w_i \cdot \frac{r_i(e)}{100} \tag{16}$$

$$\text{trust}_i(e) = \frac{w_i^{eff}(e)}{1 + u_i^{pct}(e)/10000} \tag{17}$$

where $w_i$ is the registered weight of inverter i, $r_i(e)$ is its reputation score, and $u_i^{pct}(e)$ is the relative uncertainty declared for the epoch, expressed in basis points. Reputation scales the registered weight first, so an inverter that has accumulated penalties contributes proportionally less. The declared relative uncertainty then divides the result, so an agent that declares low confidence in its own forecast receives a smaller share, which prices confidence into the allocation. The absolute uncertainty $u_i^W$ is used only by the detection layer and does not enter this expression. The allocation is proportional to the product of the trust term and the magnitude of the submitted prediction:

$$\tilde{P}_i(e+1) = P_{req}^{eff}(e) \cdot \frac{\text{trust}_i(e) \cdot |\hat{P}_i(e)|}{\sum_{j \in \varepsilon(e)} \text{trust}_j(e) \cdot |\hat{P}_j(e)|} \tag{18}$$

An inverter therefore receives a share of the request in proportion both to how much it offered and to how far that offer is trusted. The resulting value is bounded in three stages:

$$P_i^{\star}(e+1) = \text{clip}\left(\tilde{P}_i,(e+1),\ ,|\ \hat{P}_i(e)\ |\ \ P_{rated,i}\ \Delta_i^{ramp}\right) \tag{19}$$

No inverter is assigned more than it declared it could provide, more than its rated power, or a change larger than its ramp capability allows over one epoch. The first limit prevents an inverter from being assigned power it never claimed to have, so an adversary that under-reports cannot be compelled to deliver more than its declaration. If no inverter satisfies the eligibility conditions, every setpoint for the following epoch is set to zero and the microgrid operates under primary control alone.

**Input:** e — epoch number, $feederReading$

**Output:** $P^*(e+1)$ — setpoints for the following epoch

**Begin**

1. $P_{req} \leftarrow -feederReading.P_{net}$
2. $e_P \leftarrow clamp(feederReading.P_{net} - \Sigma P *_i (e), \pm E_P_{corr})$
3. $P_{req_eff} \leftarrow P_{req} - e_P$
4. $\varepsilon \leftarrow \{ i \in invs : submitted(i) \wedge status(i) = OK \wedge available(i) \}$
5. ***if*** $\varepsilon = \emptyset$ ***then*** *assign* $P_i^*(e+1) \leftarrow 0$ *for all i;* ***return***
6. ***foreach*** *i in* $\varepsilon$ ***do***
7. $\quad trust_i \leftarrow weight_i \cdot reputation_i / 100 / (1 + u_{pct_i} / 10000)$
8. $\quad denom \leftarrow denom + trust_i \cdot |P_{pred_i}|$
9. ***foreach*** *i in* $\varepsilon$ ***do***
10. $\quad alloc \leftarrow P_{req_eff} \cdot trust_i \cdot |P_{pred_i}| / denom$
11. $\quad P^*{}_i \ (e+1) \leftarrow clip(alloc, |P_pred_i|, P_{rated_i}, ramp_i)$
12. $applySupervisorySetpoints(P^*(e+1))$
13. $submitEpochReputation(e, agentIds, objectiveScores)$

**End**

*Figure 3. Inverter setpoint agreement mechanism*

Figure 3 presents the dispatch computation of the coordination protocol. The coordinator derives the target for the epoch from the feeder measurement and corrects it by the tracking error left by the previous epoch, clamped so that a single epoch of poor delivery cannot dominate the following target (lines 1-3). It then determines the eligible set, comprising the inverters that revealed a valid declaration, reported an operational status and declared themselves available (line 4). If no inverter is eligible, every setpoint is set to zero and the microgrid operates under primary control alone until the next epoch (line 5). The allocation is computed in two passes, because it is joint rather than per-inverter. The first pass computes the trust term of each eligible inverter and accumulates the normalisation denominator across the whole set (lines 6-8). The second pass assigns each inverter the share of the corrected request that its trust and its offered magnitude represent within that total (lines 9-10). No setpoint can therefore be determined without the declarations of the other participants, which is what makes dispatch a coordination step rather than a per-inverter calculation. Each resulting value is then limited by the magnitude the inverter itself declared, by its rated power, and by its ramp capability over one epoch (line 11). Finally, the coordinator writes the setpoints to the inverter contracts, where the agents read them and apply them to their primary controllers (line 12), and records the reputation score of each agent for the epoch in the Reputation Registry (line 13). The second write is an attestation and is not read by the allocation.

### 3.5. Reputation-based accountability mechanism

The reputation-based accountability mechanism translates validation outcomes into the influence of inverters on future allocations. To do this, three quantities have been defined separately because they have different roles in the accountability mechanism. Reputation expresses how far the protocol currently trusts an inverter, weight expresses how much of the coordination effort the operator intends it to carry, and the strike counter records how many verified failures it has accumulated. The allocation uses the product of reputation and weight and an inverter that recovers returns to the share it was originally assigned.

We have defined two categories of violations. A hard violation is established in a single epoch against a reference the inverter does not control, such as a missing submission or a declaration that contradicts the feeder measurement. It also adds a strike and reduces the reputation of the agent by a fixed amount. A soft violation is raised only when a detection channel observes the same inconsistency over several epochs. It reduces both the reputation and the dispatch weight of the agent, since repeated inconsistency shows that its declarations are unreliable over time. Table 33 lists the events in each category and what each effect.

*Table 3. Accountability scoring system*

| Event | Triggering Contract | Category | Reputation decrease | Weight decrease | Strikes increase |
| --- | --- | --- | --- | --- | --- |
| Missing commitment or reveal | Coordinator | Hard | Large | Unchanged | Increment |
| Capability exceeded (rated power, ramp, frequency) | Inverter | Hard | Larger | Unchanged | Increment |
| Malformed declaration (status, uncertainty) | Inverter | Hard | Large | Unchanged | Increment |
| Neighbour median gate | Coordinator | Soft | Moderate | Moderate | Unchanged |
| CUSUM threshold crossed | Coordinator | Soft | Small | Small | Unchanged |
| Physics-trust persistence reached | Coordinator | Soft | Small | Small | Unchanged |
| Uncertainty over-declaration | Coordinator | Soft | Smallest | Smallest | Unchanged |
| Clean-epoch recovery | Coordinator | - | Increment | Increment | Unchanged |

Reputation of each agent is updated as follows:

$$r_i(e+1) = \min(r_{max}, \max(0, r_i(e) - P_i^{hard}(e) - P_i^{soft}(e) + p\delta_i(e)) \tag{20}$$

Where $P_i^{hard}(e)$ and $P_i^{soft}(e)$ are the total hard and soft penalties the agent received in epoch e, p is the recovery increment, and $\delta_i(e)$ equals to 1 when the agent completes the required number of consecutive clean epochs and 0 otherwise.

The weight of each agent is updated as follows:

$$w_i(e+1) = \min(w_{max}, \max(0, w_i(e) - P_i^{soft}(e) + p\delta_i(e))) \tag{21}$$

Finally, the strike counter of each inverter is computed as follows:

$$\sigma_i(e+1) = \sigma_i(e) + n_i^{hard}(e) \tag{22}$$

Where $n_i^{hard}(e)$ is the number of hard violations the agent committed in epoch $e$.

## 4. Experimental Results

The experimental evaluation uses real-world measurement data from prosumer installations on Madeira Island, Portugal [48]. The PTProsumer dataset contains active power time series for 24 prosumers, sampled at 1-second resolution, with production and grid-level load provided as separate signals. We select four prosumers, identified in the dataset as pr1, pr2, pr3 and pr5. Each prosumer is connected to the microgrid through one grid-forming inverter, labelled A, B, C and D respectively. We use the month of June 2020 and report all results for the day of June 6th. We preprocess the raw data by resampling to one-minute mean resolution, aligning it with the epoch structure of the coordination protocol, and reindexing to a complete minute-level grid. For each prosumer, net consumption is derived by combining the production and grid power signals, with negative values clipped to zero. The resulting per-prosumer time series contain three components at one-minute granularity: production, consumption, and net power. A separate forecasting model is trained for each prosumer on that their own history, excluding every sample whose target or feature window touches the evaluation day, and its predictions serve as the agent submissions to the coordination protocol. Feeder oracle values are constructed by aggregating the measured power across all four inverters, and each inverter's feeder share is computed as its percentage contribution to the microgrid total. The mean and peak values of each inverter can be seen in Table 4.

*Table 4. Mean and peak production, consumption and net load values behind all inverters in W*

| Prosumer - Inverter | Mean Prod. (W) | Peak Prod. (W) | Mean Cons. (W) | Peak Cons. (W) | Mean Net. (W) | Peak Net. (W) |
| --- | --- | --- | --- | --- | --- | --- |
| pr1-A | 168 | 740 | 253 | 2551 | 85 | 2542 |
| pr2-B | 716 | 2330 | 172 | 2306 | -544 | 587 |
| pr3-C | 405 | 1657 | 1207 | 6176 | 802 | 6176 |
| pr5-D | 126 | 485 | 218 | 2326 | 92 | 2326 |

The parameters used across all experiments are given in Table 5 and Table 6. The first table lists the simulation deployment configuration used in all experiments, including the number of inverters, their registered capabilities, initial weight and reputation of each agent, and epoch timing values.

*Table 5. Deployment configuration*

| Parameter | Value |
| --- | --- |
| $P_{rated}$ – rated power per inverter | $10\ kW$ |
| $ramp_{Pmax}$ – ramp limit per epoch | $5\ kW$ |
| Initial reputation | $100$ |
| Initial weight | $2500\ of\ 10000$ |
| $f_{nom}$- nominal frequency | $60\ Hz$ |
| $T_e$ – epoch duration | $60\ s$ |
| $\Delta_c$ – commit window | $20\ s$ |
| $\Delta_r$ - reveal window | $20\ s$ |
| $MIN_REP_FOR_DISPATCH$ – reputation threshold for dispatch | $0$ |
| $MAX_STRIKES_FOR_DISPATCH$ – strikes threshold for dispatch | $255$ |
| Prediction | $NN\ forecaster$ |

Table 6 lists the parameters of the detection and reputation mechanisms, which are the thresholds and tolerances of each detection channel, the penalty applied for each type of violation, and the rate at which reputation recovers.

*Table 6. Detection and reputation parameters*

| Parameter | Value | Purpose |
| --- | --- | --- |
| $CUSUM_{SLACK}$ | 500 W | Per-epoch residual treated as normal error |
| $K_{MAX_W}$ | 1500 W | Ceiling on the adaptive slack |
| $ALPHA_{SLACK}$ | 2.0 | Multiplier on declared watt uncertainty |
| $CUSUM_THRESHOLD_H$ | 5000 W | Accumulated residual triggering an alarm |
| $PHYSICS_DEV_BPS$ | 2000 (20% of $P_{rated}$) | Normalised deviation threshold |
| $PHYSICS_PERSIST_M$ | 5 | Consecutive epochs before a physics alarm |
| $F_TOL_OUTLIER$ | 200 mHz | Frequency deviation from neighbour median |
| $P_TOL_OUTLIER_W$ | 3000 W | Per-unit power deviation from neighbour median |
| $OUTLIER_PERSIST_M$ | 3 | Consecutive epochs before a peer alarm |
| $MIN_NEIGH_FOR_ROBUST$ | 2 | Trusted neighbours required for the median |
| $STRIKE_PROTOCOL$ | 20 | Missing commitment or reveal |
| $STRIKE_HARD_CONSTRAINT$ | 25 | Ramp capability exceeded |
| $STRIKE_EQUIVOCATION$ | 50 | Equivocation or oracle contradiction |
| $REP_DECAY_SOFT$ | 5 | Two-witness gate |
| $REP_DECAY_CUSUM$ | 4 | CUSUM threshold crossed |
| $REP_DECAY_PHYSICS$ | 3 | Physics-trust persistence reached |
| $REP_DECAY_UNCERTAINTY$ | 2 | Uncertainty over-declaration |
| $CLEAN_EPOCHS_FOR_RECOVERY$ | 10 | Clean epochs before recovery |
| $REP_RECOVERY_AMOUNT$ | 2 | Reputation regained |
| $WEIGHT_RECOVERY_AMOUNT$ | 2 | Weight regained |

## 4.1. Coordination Effectiveness

We evaluate the effectiveness of the coordination protocol, to check if it improves the physical operation of the microgrid. We simulate the primary VSG control of each inverter, using dispatch parameters obtained through the simulation, and compare multiple configurations, covering both honest and malicious actors taking part in the system.

Each inverter applies the swing dynamics of VSG. The coordination setpoint is held constant during an epoch. Frequency is therefore an output of the power imbalance and is not a controlled variable. However, the model represents a fleet of inverters as a single entity responding to scheduled imbalance of each epoch, without network impedance, intra-epoch load variation, or specific per-inverter dynamics. The parameters are given in Table 7.

*Table 7. Physical VSG simulation parameters*

| Parameter | Symbol | Value |
|---|---|---|
| Virtual inertia constant | $H$ | $2\ s$ |
| Damping coefficient | $D$ | $20\ pu\ (5\%\ droop)$ |
| Inner loop time constant | $\tau = \frac{2H}{D}$ | $0.2\ s$ |
| Inertia constant, droop-only | $H_{droop}$ | $0.1\ s$ |
| Nominal frequency | $f_{nom}$ | $60\ Hz$ |
| Rated power per inverter | $P_{rated}$ | $10\ kW$ |
| Epoch duration | $T_e$ | $60\ s$ |
| Transient sampling interval | $\Delta t$ | $20\ ms$ |

The inertia constant and the damping coefficient are taken from reported grid-forming inverter designs [51]. The resulting inner loop time constant is 0.2 s against an epoch of 60 s, a separation of three hundred to one. The coordination protocol therefore acts on a timescale at which the primary layer has already settled. The setpoint applied during epoch e is computed from the information available at epoch $e - 1$.

Seven configurations are evaluated. The first applies droop control with no coordination, so each inverter contributes only its droop response, and the inverters never receive a coordination setpoint. All the others apply VSG as primary control and the coordination protocol applied on top. However, some run the coordination together with the detection mechanism, and some run the coordination without the detection mechanism, which means that the coordinator still allocates dispatch, but it believes every declaration, even if some agents might be lying. The first, runs a simulation where all four agents are honest, the coordination protocol is running, but the entire detection stack is switched off. The second runs an entirely honest scenario, with coordination and full detection enabled. The following two analysed cases are with an over-reporting inverter, but within the registered limits of the device. We aim to see what happens when coordination runs in this scenario with and without detection and how such a malicious actor can influence the microgrid. Finally, the last two scenario analysed are when two inverters submit slightly higher values to disrupt the neighbour median. Table 8 compares these configurations in terms of mean frequency deviation, mean imbalance and maximum RoCoF values.

*Table 8. Comparative analysis of honest, over reporter and colluder scenarios, analysing mean frequency deviation and mean imbalance if applying droop control only, VSG only, and the coordination mechanism on top of VSG*

| Configuration | Mean Freq deviation (mHz) | Mean Imbalance (kW) | Max RoCoF (Hz/s) |
| --- | --- | --- | --- |
| Droop only | 133 | 1.77 | 30.45 |
| Honest, no detection | 46.8 | 0.62 | 1.87 |
| Honest, with detection | 46.8 | 0.62 | 1.87 |
| Over-reporter, no detection | 127 | 1.693 | 1.87 |
| Over-reporter, with detection | 50.5 | 0.673 | 1.87 |
| Colluder, no detection | 222.8 | 2.97 | 1.87 |
| Colluder, with detection | 79.7 | 1.06 | 1.87 |

The results show that coordination improves the physical operation of the microgrid, lowering the mean frequency deviation from 133 mHz to 47 mHz and the mean imbalance from 1.78 kW to 0.62 kW compared to a droop-only configuration. An important finding is that detection costs nothing when all participants are honest. Both adversarial scenarios remove that benefit when detection is disabled: a single over-reporting inverter raises the mean deviation to 127 mHz, close to droop-only, while a colluding pair reaches 223 mHz and is the only configuration that leaves the operational band, in seven epochs of the day. With detection enabled, the over-reporter falls to 50.5 mHz and the colluding pair to 80 mHz. The residual cost differs because of how much capacity is excluded: removing one adversary leaves three inverters to cover the target and costs under 4 mHz, while removing two leaves only two and costs 33 mHz. Finally, the maximum rate of change of frequency is an order of magnitude lower under VSG control than under droop alone and identical across every VSG configuration, which shows that the virtual inertia limits RoCoF independently of the coordination layer built on top of it.

Figure 4 shows how the mean frequency deviation evolves during the analysed day. The two honest configurations are indistinguishable across the whole day, confirming that detection does not alter the allocation when no adversary is present, and both remain between 20 mHz and 100 mHz for most of the day. The over-reporter with detection tracks them closely throughout, while the same scenario without detection sits around 120 mHz and overlaps the droop-only configuration for much of the day. The colluding scenario without detection is the worst, above 200 mHz for almost the entire day, never converging towards the honest configurations and remaining above droop-only for most of it. When detection is enabled in that scenario, the deviation starts at 240 mHz, falls below 110 mHz within the first hundred epochs as the adversaries lose their allocation, and then tracks the honest configurations with a small but persistent gap. Around epoch 700, all configurations rise together, which follows a period of high variability in the measurement data and is not attributable to any of the mechanisms evaluated.

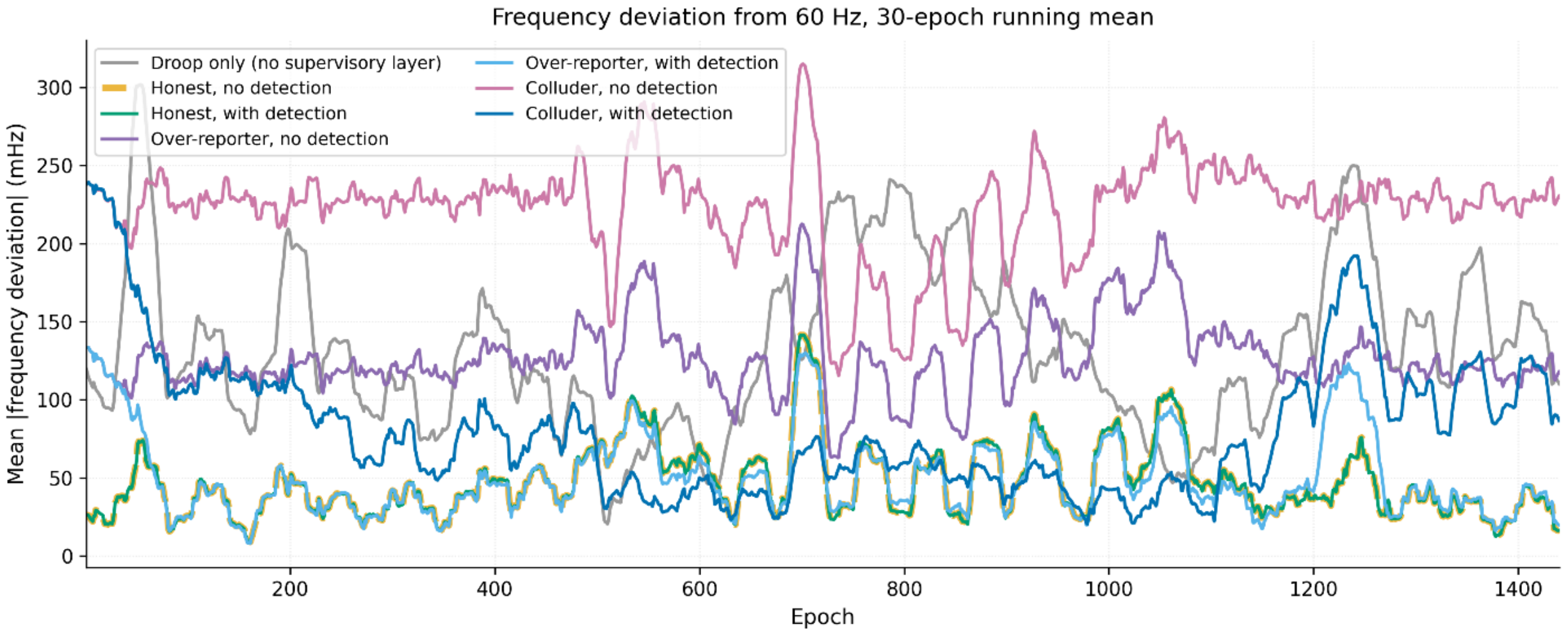

*Figure 4. Mean absolute frequency deviation over a full day, with a 30-epoch running mean*

## 4.2. Prediction uncertainty impact on coordination

This section evaluates how the two uncertainty values each agent declares, affects the coordination. The agents declare two uncertainty values with every prediction: the relative value scales the trust term in the dispatch allocation, and the absolute value sets the per-inverter detection slack. We are interested in how the confidence an agent declares in its own forecast propagates into the coordination outcome.

The measurement data of the four inverters from the scenario make their predictions very different, as shown in Table 9, which reports the uncertainty each agent declares over the evaluation day. Inverters A, B and D declare a mean absolute uncertainty between 46 W and 116 W, while inverter C declares 481 W, an order of magnitude higher, because its consumption is more volatile. This outcome is due the measurement data, and the coordination mechanism is meant not consider a participant which is harder to forecast, as a badly behaving one.

*Table 9. Declared uncertainty and dispatch share per inverter, honest scenario*

| Inverter | Mean $u_{pct}(bps)$ | Mean $u_w(W)$ | Mean dispatch share (%) |
| --- | --- | --- | --- |
| A | 2623 | 46 | 11.98 |
| B | 4094 | 116 | 30.17 |
| C | 5000 | 481 | 46.99 |
| D | 3552 | 104 | 10.86 |

The CUSUM detector ignores deviations smaller than a slack, so that normal forecast error does not raise an alarm. With a single slack for the whole microgrid, one value must suit every inverter. We compare two global values, 500 W and 1500 W, with the adaptive slack, which sets the slack of each inverter from the uncertainty its agent declares. To measure the cost of each setting, we placed an over-reporting adversary on inverter A and then on inverter C, adding 1000 W to every prediction, and recorded when it was detected and how much energy was misallocated. We also counted the false penalties each setting causes when all agents are honest. Table 10 reports the results.

*Table 10. Slack configuration effects*

| Adversary agent | Declared $u_W$ (W) | Slack setting (W) | Slack applied (W) | Detected at (epoch) | Energy misallocated (kWh) | False penalties if agents are honest |
|---|---|---|---|---|---|---|
| A | 46 | 500 (global) | 500 | 12 | 6.4 | 0 |
| | | 1500 (global) | 1500 | never | 21 | 0 |
| | | Adaptive | 500 | 12 | 6.4 | 0 |
| C | 481 | 500 (global) | 500 | 8 | 19.9 | 18 |
| | | 1500 (global) | 1500 | 516 | 24.2 | 5 |
| | | Adaptive | 884 | 16 | 16.9 | 6 |

Inverter A forecasts accurately, with a declared uncertainty of 46 W, and never receives a false penalty under any setting. For A, the wide 1500 W slack only helps an adversary: the 1000 W bias is never detected and 21 kWh are misallocated, against 6.4 kWh under the other two settings. Inverter C has much more volatile consumption, declares 481 W, and is the only inverter that needs a wider tolerance. Under the 500 W slack it receives 18 false penalties while honest. The adaptive setting gives C a slack of 884 W, which reduces the false penalties to 6, detects the adversary at epoch 16 against epoch 516 under the wide slack, and gives the lowest misallocation of the three settings. C is nevertheless the most damaging position for an adversary under every setting, at 16.9 to 24.2 kWh, because it already holds 47% of the dispatch and has the widest legitimate tolerance to hide in.

The declared uncertainty correlates only weakly with the real error, at 0.29 across the four inverters. This is enough to separate a volatile inverter such as C from the stable ones, which is where the benefit of the adaptive slack comes from, but not enough to predict the error of an individual forecast.

## 4.3. Resilience and reputation dynamics

This section evaluates how the detection and reputation mechanisms behave when one of the inverters does not follow the protocol. We aim to see if the coordinator smart contract detects the malicious AI agents and decreases the dispatch share without affecting the honest inverters and the contribution of each validation mechanism considered. All experiments in this section use the four inverters in a full-mesh neighbour topology, meaning that every inverter has the other three as neighbours. Each run covers the same full day, containing 1440 epochs of 60 seconds each. Inverters start with reputation of 100 and dispatch weight of 2500. The detection parameters used in all experiments are listed in Table 8.

To test adversarial resilience and reputation dynamics, we consider 5 scenarios, one honest baseline and three adversarial on es. In all adversarial scenarios, only inverter D or C deviate from honest behaviour, while A and B submit the ground-truth predictions from the Madeira dataset.

- **Honest baseline:** all four inverters submit the ground-truth predictions. This scenario has the role of ensuring that no false positive is detected during normal operation.
- **Intermittent reporter:** Inverter D fails to submit predictions in some epochs. They simply do not submit commits or reveals, so the coordinator should detect no participation tuples for D. This attacks protocol compliance and should be caught as a missing submission strike.
- **Ramp violator:** Inverter D submits predictions that break the ramp constraint, meaning the difference between two consecutive predictions exceeds the threshold. This also attacks hard constraints and should be caught.
- **Over-reporter:** Inverter D submits predictions that are consistently higher than the expected value derived from the feeder oracle, trying to inflate its share. The predicted values stay within the physical bounds of the inverter, so no hard constraints are violated. Predictions look plausible, so only a statistical pattern over many epochs gives the adversary away. This attack should be caught by the soft evidence layer.

- **Colluder:** Two inverters, C and D, coordinate and both submit predictions consistently higher than their expected values, trying to inflate the dispatch sharing of the colluding group and disrupt the neighbour-median reference of honest inverters. This means that half of participants are Byzantine, above the classical consensus threshold of n/3. This attack targets the soft evidence layer and tests whether coordinator can still protect the two honest inverters.

The experiments are designed to test three specific claims about the detection and reputation mechanism:

1. **Detection:** for every adversarial scenario, the coordinator identifies the malicious inverter, and its reputation and dispatch weight decrease over time. The specific mechanism that is triggered depends on the attack: protocol strikes for intermittent reporter, hard constraint strikes for the ramp violator, and soft penalties for the over-reporter and the colluders.
2. **Honest agent safety:** honest inverters end the run with reputation close to 100 and do not suffer lasting penalties. Experiments aim to analyse if the neighbour-median channel falsely flags honest inverters when the adversary skews the median. The trust filter and two-witness rule keep the false-positive rate low in practice.
3. **Allocation impact:** the share of the dispatch assigned to the adversary in the last epoch is close to zero.

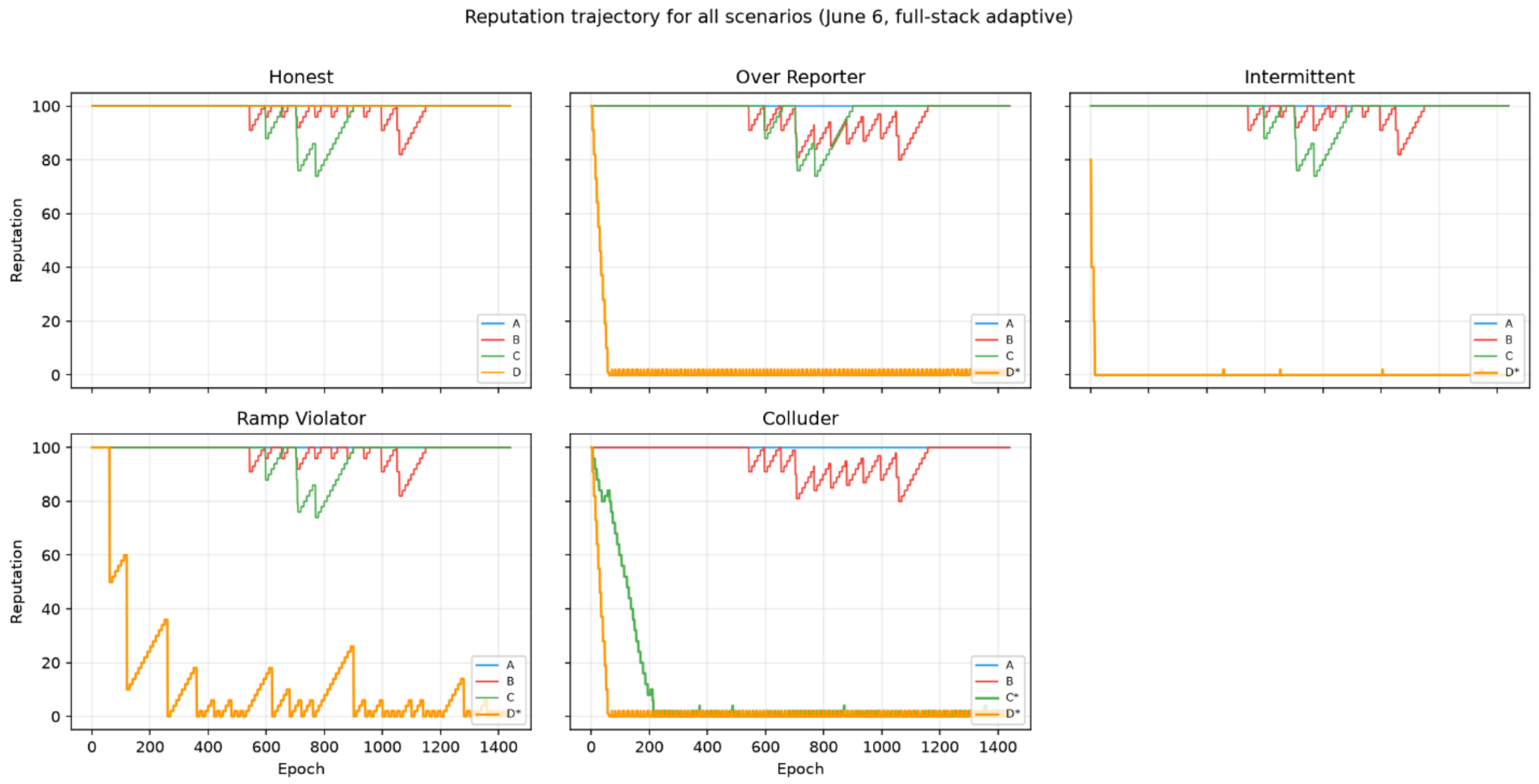

*Figure 5. Reputation trajectory for all scenarios*

Figure 5 shows the reputation trajectory of all four inverters across the five scenarios, and Table 11 summarises the final reputation and dispatch weight of each inverter after a full day of 1440 epochs. In the honest scenario, all four inverters end the day at reputation 100, and their dispatch weights exceed the initial 2500, which shows that the clean-epoch recovery mechanism restores both quantities faster than the occasional false penalty removes them. The eighteen soft penalties recorded per inverter over the day are absorbed without any honest inverter approaching exclusion.

*Table 11. Summary table of reputation and weight for all scenarios*

| Scenario | Adversary | Inverter A | Inverter B | Inverter C | Inverter D |
| --- | --- | --- | --- | --- | --- |

| | | Rep | Weight | Rep | Weight | Rep | Weight | Rep | Weight |
|---|---|---|---|---|---|---|---|---|---|
| Honest | - | 100 | 2786 | 100 | 2706 | 100 | 2734 | 100 | 2788 |
| Intermittent | D | 100 | 2786 | 100 | 2666 | 100 | 2734 | 2 | 359 |
| Ramp Violator | D | 100 | 2786 | 100 | 2701 | 100 | 2734 | 0 | 2508 |
| Over Reporter | D | 100 | 2786 | 100 | 2706 | 95 | 2734 | 2 | 2722 |
| Colluder | C, D | 100 | 2786 | 100 | 2666 | 0 | 1177 | 2 | 369 |

Each adversary is caught by a different part of the mechanism. The intermittent inverter D, which skips submissions, receives a protocol strike from the first epoch and loses its dispatch by epoch 16. The ramp violator D is rejected locally at every violation and ends at reputation 0. Its weight stays close to 2500 because hard strikes do not reduce weight, but at zero reputation it receives no allocation. The over-reporter D stays within its registered limits, so the feeder-anchored detectors catch it instead, penalising it within five epochs and removing it from the dispatch by epoch 62. In this scenario C loses a few reputation points through median poisoning but is never excluded.

The colluder scenario is the hardest, since two of the four inverters lie together. Both are penalised within six epochs and lose their dispatch, D by epoch 62 and C by epoch 215, while A and B keep full reputation. This works because CUSUM and the physics-trust anchor compare each inverter with its own feeder-derived expected power, so the two colluders cannot cover for each other. The neighbour-median check drops out: once both colluders are marked untrusted, too few trusted neighbours remain to compute a median, and the check is skipped.

*Table 12. Detection mechanism performance analysis*

| Scenario | Adversary | Epochs to first penalty | Epochs to zero dispatch | Kept penalized after alarm (%) | False penalties on honest inverters (per day) |
|---|---|---|---|---|---|
| Honest | - | - | - | - | 18 |
| Intermittent | D | 1 | 16 | 100% | 18 |
| Ramp Violator | D | 61 | 261 | 95.80% | 18 |
| Over Reporter | D | 5 | 62 | 99.70% | 18 |
| Colluder | C, D | 6, 5 | 215, 62 | 99.70% | 12 |

The performance of the detection mechanism has been analysed and reported in Table 12. An adversary is penalised within six epochs of its first deviation in three of the four adversarial scenarios and loses its dispatch entirely between 16 and 261 epochs later, depending on the attack. The intermittent adversary is excluded fastest, because every missing submission draws a protocol strike, while the colluding inverter C takes longest, because the neighbour-median channel is unavailable and exclusion rests on the feeder-anchored detectors alone. The ramp violator is the exception, taking 61 epochs to its first penalty, since its declarations remain within the ramp limit until that point. Once penalised, an adversary remains penalised for at least 95.8% of its remaining deviating epochs. The cost on honest inverters is twelve to eighteen soft penalties over a full day of 1440 epochs, none of which is sufficient to affect eligibility.

## 5. Discussion

In the following, we discuss the main practical and operational aspects of the proposed blockchain-based coordination mechanism for agents representing inverters, focusing on security aspects, real-world applicability regarding scalability of the solution, and effectiveness of detection in certain attack cases.

## 5.1. Security analysis

We analyse the security of the coordination protocol considering the following threats: biased declarations, adaptive submissions, identity-based attacks during enrolment, transaction ordering and censorship by block producers, compromise of the feeder oracle that may affect the integrity of the detection reference, resource exhaustion through topology configuration, malformed declarations and gaming of the reputation recovery mechanism. The threats considered, protocol mechanisms that addresses each of them, and the exposure of the system that remains, are analysed in Table 13.

*Table 13. Threats and mechanisms that address them*

| Threat | Adversary behaviour | Protocol mechanism to address it |
| --- | --- | --- |
| Biased declarations | Alters forecasts to obtain larger share | CUSUM, physics-trust gate, neighbour median |
| Adaptive submission | Adjust forecast by observing others | Commit-reveal with nonce, each epoch |
| Identity-based attacks | Create several identities to dominate allocation | Permissioned enrolment, ERC-8004 Identity Registry |
| Block producer censorship | Block producer omits the reveal of an honest agent, which receives a strike | Validator diversity of the distributed ledger |
| Oracle compromise | Falsifies the feeder measurement | Per inverter measurement |
| Resource exhaustion | Inflates neighbour set to make detection too expensive | Only operator can set neighbour sets in the Microgrid Registry |
| Malformed declarations | Floods the protocol with invalid declarations | Local validation in the Inverter contract |
| Reputation gaming | Alternates short deviation bursts with clean epochs to avoid detection | Penalties reset recovery counter; Strikes are permanent |

Biased declarations have already been analysed in the previous Section, where we saw how the coordination protocol handles 4 types of malicious actors and why each detection channel is important for the protocol. Another threat case is if a malicious agent tries to adapt their submission by observing others, and our system prevents this threat by using a commit-reveal mechanism with a unique nonce each epoch. However, it does not address the ordering of transactions by the block producer. On a permissioned chain with a small validator set, a producer can omit the reveal transaction of an honest inverter from the block it proposes. The coordinator then records a missing submission and applies a protocol strike, so an honest inverter can be driven towards exclusion without committing any protocol violation. Therefore, the higher number of validators there is, the less influence it has on block production.

In case of an identity-based attack, an adversary creates multiple identities to increase its influence on the coordination process. In the context of the coordination protocol, this would allow an attacker to dominate the neighbour-median pool of an honest inverter, or to claim a larger share of the dispatch allocation. Participation in our system is permissioned, so this attack is mitigated. Inverters are enrolled by the microgrid operator in the *Microgrid Registry* and *Identity Registry*, and the coordinator verifies the agent identifier of each participant before processing its submission.

A compromise of the feeder oracle affects the reference against which the CUSUM detector and the physics-trust anchor operate. In our case this compromise is not all-or-nothing, because the oracle publishes a per-inverter measurement vector rather than a single aggregate. If the metering of one inverter is compromised, the expected value derived for that inverter becomes unreliable, and the two feeder-anchored channels lose their independence for that inverter alone. Detection of the other participants is unaffected, since their expected values are derived from their own meters. A compromise of the point of common coupling measurement is more severe, because the coordination target is derived from it and the whole epoch is affected. Deployments that require stronger guarantees may use redundant metering with threshold attestation, so that a reading is accepted only when a quorum of independent meters agrees. If the oracle does not publish for an epoch, the coordinator cannot compute the target, coordination is suspended, and the inverters continue to operate under primary VSG control alone.

Resource exhaustion may occur when an adversary inflates a parameter that drives the cost of a coordinator transaction until it can no longer be mined. Detection finalization scales linearly with the neighbour count of each participant, so a sufficiently dense topology would raise the cost of that transaction beyond what a block can accommodate. This is not exploitable in our design, because neighbour sets are assigned by the microgrid operator through the Microgrid Registry and are writable only by the registry owner.

A declaration that exceeds the rated power or the ramp capability of the inverter is rejected at the point of submission and is never forwarded, so the cost of evaluating it falls on the transaction of the inverter that produced it rather than on the coordinator. An adversary submitting malformed declarations therefore pays for its own rejection and cannot inflate the cost of the transaction that serves the whole microgrid.

Finally, an adversary may attempt to game the reputation recovery mechanism rather than attack the detection layer directly. Reputation recovers by a fixed increment after a number of consecutive clean epochs, and any penalty resets the counter, so an adversary that alternates between violating and complying can in principle retain standing while deviating part of the time. We evaluated this attack directly, sweeping the length of the violations against the length of the clean interval between bursts. The attack succeeds, and its success depends on the burst length rather than on the proportion of epochs in which the adversary deviates. An adversary deviating for two epochs and then complying for ten retains a mean reputation of 95 and its full dispatch share, because the CUSUM statistic accumulates across consecutive epochs and a burst shorter than the accumulation time never raises an alarm. An adversary deviating for the same proportion of epochs in longer bursts is reduced to a reputation of 12 and loses most of its allocation. Attacking more aggressively is counterproductive. As with collusion in auction mechanisms, this class of attack cannot be eliminated by the detection rules alone, and the realistic goal is to bound the achievable benefit, which the burst-length dependence does.

## 5.2. Performance and Scalability

We have evaluated the on-chain costs and execution times of the coordination protocol across microgrid configurations ranging from 10 to 100 inverters. All experiments are executed on a local Hardhat-based permissioned blockchain environment, with each configuration run for 5 epochs. We report the averages over epochs 2 and 5, because the first epoch incurs higher gas costs due to initial storage slot allocation. We configure each inverter with 5 neighbours for the median consistency check, reflecting a realistic microgrid topology scenario. We aim to measure gas consumption for each major protocol phase: feeder oracle posting, target computation, per-inverter commit and reveal, finalize detection and dispatch computation.

*Table 14. Gas costs for major blockchain operations, with 5 neighbours per inverter*

| N | Post Feeder | Compute Target | Commit | Reveal | Finalize Det. | Compute Disp. | Total Epoch |
| --- | --- | --- | --- | --- | --- | --- | --- |
| | | | **(per inverter)** | | | | |
| 10 | 191497 | 123502 | 96647 | 314990 | 950307 | 1121830 | 6503506 |
| 20 | 222041 | 128016 | 96647 | 314990 | 1818964 | 2172448 | 12574209 |
| 30 | 252587 | 132533 | 96647 | 314991 | 2695280 | 3224085 | 18653613 |
| 40 | 282358 | 139025 | 96647 | 314991 | 3581227 | 4278317 | 24746437 |
| 50 | 334984 | 143543 | 96647 | 314991 | 4472856 | 5331985 | 30865266 |
| 100 | 509053 | 168171 | 96647 | 314991 | 9047887 | 10617185 | 61506104 |

The experiments, represented in Table 14 show that per-inverter costs remain constant. Commit operations cost around 96,600 units of gas and reveal operations around 315,000 units of gas. The difference is expected, since the reveal transaction contains the full declaration, re-hashes it, verifies the commitment and performs the local, per inverter agent validation, while the commit registers a single hash. Target computation scales only slightly with the number of inverters, while post feeder receives an array with the contribution of each inverter and grows from 191,000 gas at 10 inverters to 509,000 gas at 100.

The two coordinator operations scale linearly with the number of participants. Between 10 and 100 inverters, both detection finalization and dispatch computation grow by a factor of about 9.5, and the total gas per epoch grows from 6.50M to 61.51M. From 50 inverters upwards this total exceeds a 30M-gas block, but it is spread over many separate transactions. Table 15 reports, for each number of inverters N, the transactions required per epoch, the throughput they require, and the size of the largest single transaction.

*Table 15. Transaction count, throughput requirement and block occupancy per epoch, $T_e = 60\ s$, 5 neighbours per inverter, 30M block gas limit*

| N | Tx / epoch (2N+4) | Required throughput (Tx / s) | Largest single tx (gas) | % of block limit | Min. blocks / epoch |
|---|---|---|---|---|---|
| 10 | 24 | 0.4 | 1121830 | 3.74 | 1 |
| 20 | 44 | 0.73 | 2172448 | 7.24 | 1 |
| 30 | 64 | 1.07 | 3224085 | 10.75 | 1 |
| 40 | 84 | 1.4 | 4278317 | 14.26 | 1 |
| 50 | 104 | 1.73 | 5331985 | 17.77 | 2 |
| 100 | 204 | 3.4 | 10617185 | 35.39 | 3 |

Each epoch requires 2N + 4 transactions, from 24 at 10 inverters to 204 at 100, which corresponds to a required throughput between 0.40 and 3.40 transactions per second over a 60-second epoch. The largest single transaction is the dispatch computation, which grows from 1.1M gas at 10 inverters to 10.6M gas at 100, occupying between 3.7% and 35.4% of a 30M-gas block. All transactions of an epoch fit in a single block up to 40 inverters and require at least two blocks at 50 inverters and three at 100, so every configuration evaluated completes well within one epoch.

*Table 16. Identity and attestation gas cost per inverter, per epoch*

| N | Attestation per inverter (gas) | Identity resolution per inverter (gas) | Identity and attestation per inverter (gas) | Shares of epoch total (%) |
|---|---|---|---|---|
| 4 | 82,929 | 8,423 | 91,352 | 9.3% |
| 10 | 79,207 | 8,056 | 87,263 | 9.2% |
| 50 | 77,576 | 7,904 | 85,480 | 9.1% |
| 100 | 77,373 | 7,938 | 85,310 | 8.7% |

Table 16 reports the per-inverter cost of the identity layer in each epoch. Resolving the agent identifier during reveal costs about 8,000 units of gas per inverter and writing the epoch score of each agent to the Reputation Registry costs about 77,000 units of gas. Both stay nearly constant as the microgrid grows: the combined cost per inverter falls only from 91,352 units of gas at 4 inverters to 85,310 at 100, and accounts for close to 9% of the total epoch cost in every configuration, most of it from the registry write.

## 5.3. Detection effectiveness

This section investigates the effectiveness of detection in various adversarial scenarios, varying certain parameters that might affect how well or fast those malicious actors are caught. First, we have analysed the bias an agent must add to its prediction before the protocol detects it and removes it from dispatch. The results are reported in Table 17.

*Table 17. Analysis of protocol effectiveness under various bias amounts added by malicious actors*

| Bias added by A to each prediction (W) | Detected at (epoch) | First excluded at (epoch) | Share held at the end of the day (%) | Misallocated energy to A (kWh) |
| --- | --- | --- | --- | --- |
| 100 | Never | Never | 17.8 | 3.0 |
| 250 | Never | Never | 25.1 | 6.1 |
| 400 | 1022 | Never | 31.1 | 8.9 |
| 500 | 968 | Never | 34.7 | 10.6 |
| 600 | 52 | Never | 37.9 | 12.4 |
| 750 | 21 | 303 | 7.9 | 7.5 |
| 1 kW | 12 | 126 | 0 | 6.4 |
| 1.5 kW | 7 | 65 | 0 | 6.2 |
| 2 kW | 5 | 41 | 0 | 6.1 |
| 3 kW | 4 | 29 | 0 | 6.3 |

A bias of 250 W or less is never detected, and A ends the day holding up to 25% of the dispatch, against about 12% when honest. Between 400 and 600 W the detector raises alarms but never excludes A, which keeps up to 38% of the dispatch. Detection alone does not exclude an adversary: each alarm reduces its reputation by a fixed amount, while the clean epochs between alarms count towards recovery. At 600 W, A raises an alarm only every 50 epochs and recovers slightly more in between than it loses at each alarm. From 750 W upwards the alarms come often enough to outpace recovery, and A is excluded, faster as the bias grows, down to 29 epochs at 3000 W. The misallocated energy is largest at 600 W, 12.4 kWh, where the bias is large enough to matter but A stays in the dispatch all day. A larger bias is caught quickly and misallocates only about 6 kWh, so the most damaging attack sits just below the point where exclusion starts.

Reputation recovers by a fixed increment after several consecutive clean epochs, so an adversary could alternate between deviating and complying to remain within the mechanism. Table 18 reports the outcome for a range of attack patterns at a bias of 1.5 kW. The outcome depends on the length of each burst. At this bias the CUSUM sum needs about five consecutive deviating epochs to reach its threshold, and it falls back towards zero during honest epochs. A two-minute burst therefore never raises an alarm, and the adversary keeps full reputation and its whole dispatch share while gaining 2.2 kWh over the day. Ten-minute bursts followed by fifty honest minutes deviate for the same fraction of the day, but each burst is long enough to trigger alarms, and the adversary falls to reputation 33 with less than half its share. Attacking more often is counterproductive: at ten minutes on and ten off, the adversary drops to reputation 1 and gains only 0.9 kWh.

*Table 18. Effect of attack pattern on adversary reputation and energy gain, 1.5 kW bias*

| Attack pattern | Reputation retained (out of 100) | Shares held (%) | Energy gained (kWh) |
| --- | --- | --- | --- |
| 2 min on, 10 min off | 100 | 25.4 | 2.2 |
| 2 min on, 20 min off | 100 | 25.4 | 1.2 |
| 5 min on, 50 min off | 98 | 24.6 | 1.1 |
| 5 min on, 30 min off | 93 | 23.5 | 2 |
| 10 min on, 50 min off | 33 | 11.7 | 1.2 |
| 10 min on, 10 min off | 1 | 1.7 | 0.9 |
| 20 min on, 10 min off | 1 | 1.1 | 0.7 |

Figure 6 shows the reputation of all four inverters under the colluder scenario, for each detection arm. Inverters C and D lie at the same time, so exactly half the participants are honest, and the neighbour median alone cannot separate them. Without any detection, all four remain at full reputation for the whole day and the adversaries are never distinguished from the honest pair.

With the neighbour median alone, colluder D falls to zero within roughly 100 epochs, but the honest inverters follow shortly afterwards, and colluder C is penalised last. The channel identifies the honest pair as the outliers, because the colluders hold half the votes and pull the median toward their own values. The trimmed mean fails the same way and faster, since a less robust aggregator removes what little protection the peer channel provided.

The arms that include a feeder-anchored channel separate the two groups: A and B stay at full reputation while both colluders are driven to zero. Under the physics channel alone the separation is incomplete, as colluder C recovers to full reputation before the end of the day once its deviation becomes intermittent and the clean-epoch recovery outpaces the penalties. Adding CUSUM prevents this, since it accumulates the residual across consecutive epochs rather than testing each one independently, so a persistent bias keeps the statistic above its threshold. The full stack changes little for D but drives C to zero sooner.

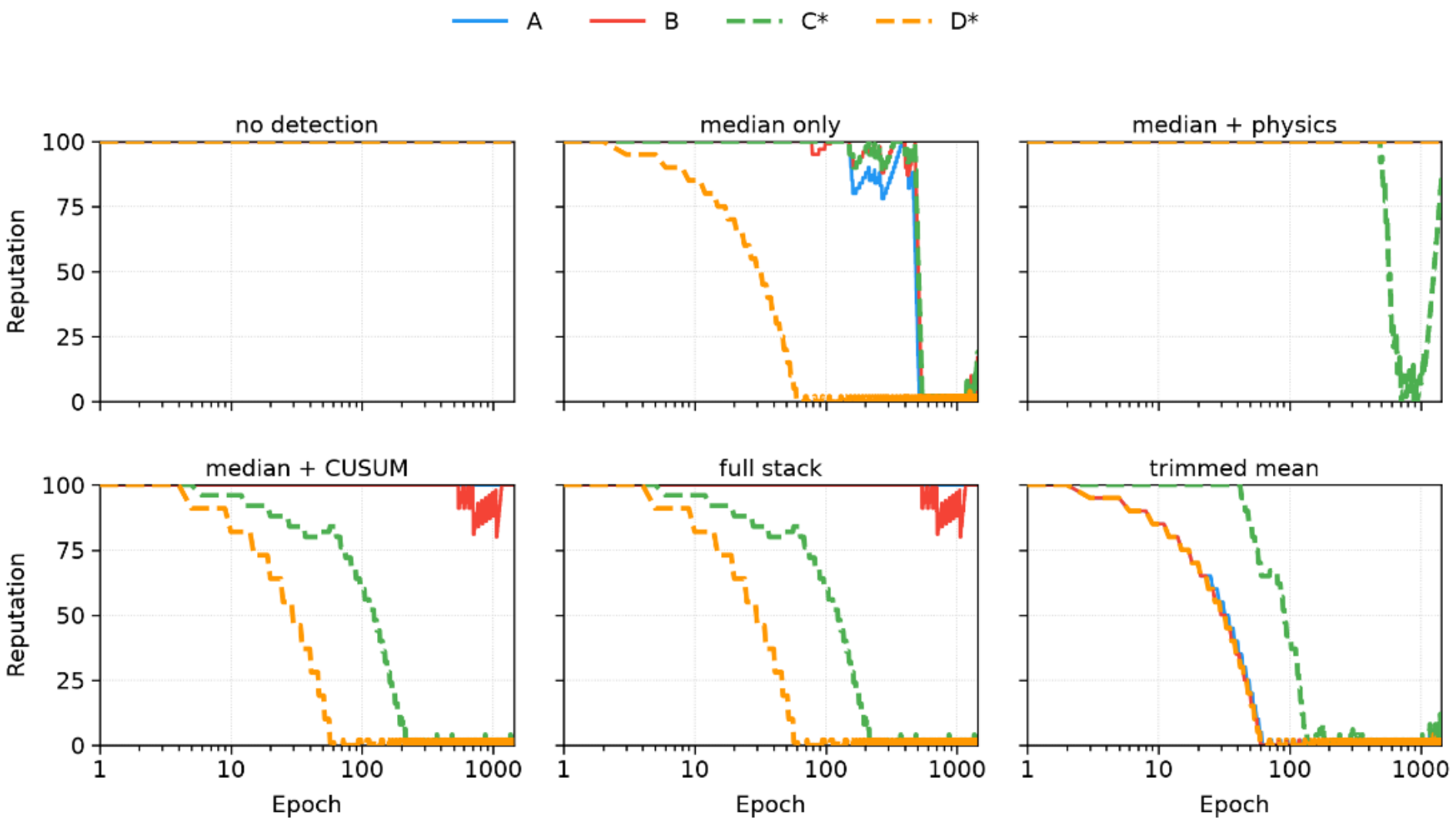

*Figure 6. Reputation analysis with different detectors activated*

Figure 7 reports the consequence for dispatch in different cases of detection activation. The adversaries hold half the capacity of the microgrid, so 50% is the share they retain if the mechanism does nothing, which is what the no-detection arm shows for the entire day. The full stack and the median with CUSUM overlap throughout and are the only arms that remove the adversaries: they separate from the capacity line within the first ten epochs, fall below 5% by epoch 200, and reach zero for the remainder of the day. The physics channel alone holds the adversaries at their capacity share for most of the day and then oscillates between 35% and 50% after epoch 500. The median alone reduces the share to roughly 33% for several hundred epochs, but returns above 60% after epoch 500, once the honest inverters have themselves been penalised and the allocation no longer distinguishes between the two groups. The trimmed mean is the worst case: the adversaries exceed their capacity share within twenty epochs and hold the entire dispatch from epoch 60 onward, because the aggregator penalises the honest inverters more heavily than the attackers.

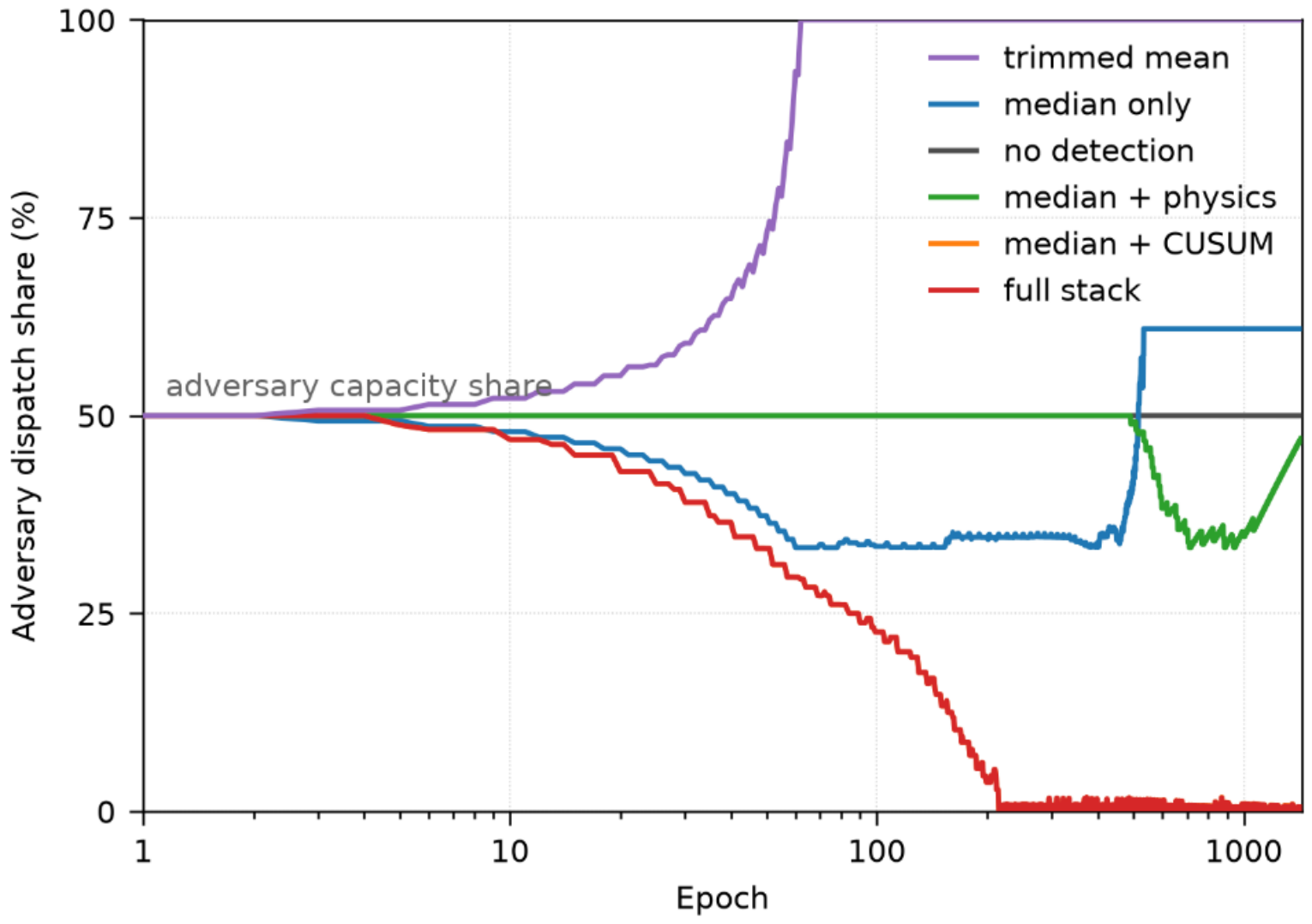

*Figure 7. Dispatch share percentage with various detection channels activated*

## 6. Conclusion

In this paper, we presented a decentralized coordination mechanism for grid-forming inverters, in which each inverter is represented by an AI agent operating under blockchain-based accountability. Each agent runs a neural network trained on the history of its own inverter measurements, which forecasts production and consumption for the next minute and declares how uncertain it is about that forecast. The agent is linked on-chain to its inverter, through the ERC-8004 identity and accountability standard, and interacts with the coordination protocol through the inverter smart contract associated with each agent. The coordination protocol works in epochs, where each epoch a sequence of well-defined steps occurs. Agents first commit a hash of their declaration, then reveal it in a certain time window, and the inverter smart contract checks whether the values were registered on time and within the registered capabilities of each physical inverter. Then, the coordinator does multiple physics-based checks, against an independent feeder measurement and against predictions of other agents that are neighbours. Based on all these verifications, the reputation of the agent is updated through the ERC-8004 specific smart contracts. Physical dispatch is computed based on the reputation of each agent and its declared uncertainty, and every penalty and recovery is recorded on-chain. Primary control is executed in parallel for each inverter, using the virtual synchronous generator mechanism, and the output of the coordination mechanism is fed periodically as updates to the primary control mechanism.

The evaluation results demonstrate the effectiveness of the proposed coordination mechanism. In the absence of malicious behaviour, the detection protocol introduces no significant degradation in microgrid performance relative to the baseline configuration without detection. Through the virtual synchronous generator primary control, the mean frequency deviation was reduced from 133 mHz under droop control alone, to 47 mHz. Without detection enabled, a single over-reporting agent raised the deviation to 127 mHz, and a pair of slightly over-reporting agents raised it to 223 mHz, worse than with droop control alone. However, with detection enabled, these deviations were reduced to 50.5 mHz and 80 mHz. This colluding scenario is the hardest malicious case to detect, and the feeder-based detection successfully isolated these agents in 6 epochs, while the neighbour median alone would have penalised honest inverters too. The detection tolerance has been successfully adjusted to the declared uncertainty of each agent, which reduced false penalties on the least predictable inverter from 18 to 6 per day, without exposing accurate agents. The protocol cost grows linearly with the number of inverters, and the largest transaction uses 35% of a 30M-gas block, at a scenario of 100 inverters.

Nevertheless, the proposed approach involves several trade-offs and limitations that need further consideration. Dispatch is allocated among the forecasts agents declare, so when an agent is excluded, its share cannot move to the others, so primary control absorbs the difference. Agents could also declare their unused capacity and the protocol could redistribute the unallocated share of a malicious inverter. An adversary that attacks in short bursts can keep its reputation, by leveraging the fact that the cumulative detector needs several consecutive deviations to raise an alarm. The uncertainty agents declare weakly correlates to their real error, so it separates volatile inverters from stable ones but cannot track individual forecasts, thus an adversary that inflates its own uncertainty remains untested. Finally, the evaluation covers four inverters with real measurements from a single day with a partially steady model of the physical system. The next step is to test the coordination mechanism on a larger microgrid with a unique topology, several days of data and a network-resolved simulation.

## 7. Acknowledgements

This work was supported by the project “Romanian Hub for Artificial Intelligence-HRIA”, Smart Growth, Digitization and Financial Instruments Program, MySMIS, Romania no. 334906.